\documentclass[10pt,twocolumn,letterpaper]{article}

\usepackage[pagenumbers]{cvpr} %

\newcommand{\suppsec}[1]{Suppl.~Sec.~\ref{#1}} 

\usepackage{capt-of}
\usepackage{placeins}
\AtBeginDocument{\crefname{table}{Table}{Tables}}

\definecolor{cvprblue}{rgb}{0.21,0.49,0.74}
\usepackage[pagebackref,breaklinks,colorlinks,allcolors=cvprblue]{hyperref}

\title{Models, but Not Humans, Show a Hand Bias in Gaze Target Estimation}

\author{%
Srijita Karmakar\textsuperscript{1} \quad
Ziqi Wen\textsuperscript{2} \quad
Miguel P.\ Eckstein\textsuperscript{1,2}\\[2pt]
University of California, Santa Barbara\\
\textsuperscript{1}Psychological \& Brain Sciences \quad
\textsuperscript{2}Computer Science\\
{\tt\small srijita@ucsb.edu}\\[2pt]
{\small Code: \url{https://github.com/srijitakarmakar/hand-bias-gaze}}
}

\begin{document}
\twocolumn[{%
\renewcommand\twocolumn[1][]{#1}%
\maketitle
\begin{center}
  \centering
  \includegraphics[width=\textwidth]{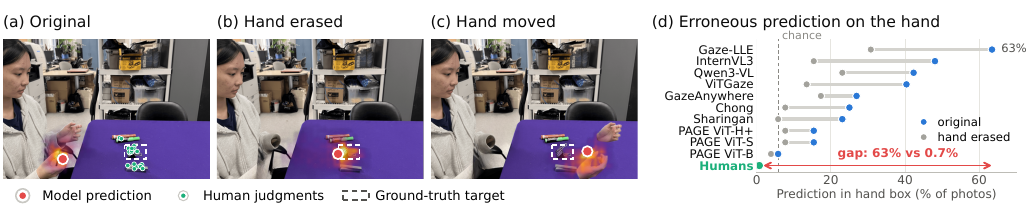}
  \captionof{figure}{\textbf{Gaze target estimation models erroneously predict the person's hand; humans do not.} (a)~When asked to ``click where the person in the image is looking at'', human observers choose the target or the object next to it (green dots, one per observer in the lab study), and none of the 110 observers who judged this photograph chose her hand, whereas Gaze-LLE~\cite{ryan2025gazelle} places its prediction (heatmap and red point) on her hand. (b)~When the hand is erased, the prediction moves toward the true target. (c)~When the hand is moved away from its original location, the model's prediction tracks it. (d)~Percentage of the 52 photographs of our GWI set (Gaze Winograd Images, Sec.~\ref{sec:gwi}) in which each model's prediction falls on the hand, which is never the gaze target, in the original (blue) and after the hand is erased (gray; same box, now background), compared with human observers (mean percentage of the photographs each observer judged; 5,850 judgments) and chance (dashed line). The red arrow marks the gap between humans and the most affected model. For the two vision-language models, a prediction counts as on the hand when the free-text answer names the hand or the held object.}

  \label{fig:teaser}
\end{center}
\vspace{0.5em}
}]

\begin{abstract}
Gaze target estimation is the prediction of where a person in an image is looking. Existing models for gaze target estimation are trained and evaluated on natural images wherein people's hands often touch or hold their gaze targets. We reveal that many of these models predict the person's hand rather than the true gaze target, whether or not the hand holds an object, a bias human observers do not share. Using a controlled set of 52 photographs of real scenes in which we spatially separate the hand and the gaze target by construction, we compare ten models across dedicated gaze target estimation architectures as well as general-purpose vision-language models, against 225 human observers. Humans chose the hand in only 0.7\% of the photographs they judged (5,850 judgments), whereas models chose it in up to 63\% of photographs. Digitally removing the hand reduced hand predictions by 13 to 31 percentage points in six of the ten models, and every gaze target estimation model placed less of its heatmap on the hand, even when the hand held nothing. This shows that the hand itself attracts these predictions. Using over 5,600 controlled image manipulations, we show that a hand moved into the scene pulls every gaze target estimation model's prediction, increasingly as it enters the person's line of sight, and that seven of eight models prefer hands over equally salient objects. Further, we show that removing the training images where the gaze target is in or near the hand reduces the hand bias of Gaze-LLE from 63\% to 38\% at little cost to benchmark accuracy, and that of a second architecture, ViTGaze, from 40\% to 19\%, whereas randomly removing the same number of training images does not. Crucially, accuracy on the commonly used GazeFollow benchmark is not significantly correlated with this bias on our controlled dataset. Thus, our dataset and counterfactual manipulations provide a direct test of this bias that standard benchmarks miss.
Code, human data and a hand-bias test for gaze models: \url{https://github.com/srijitakarmakar/hand-bias-gaze}.
\end{abstract}

\section{Introduction}
\label{sec:intro}

Deep neural networks continue to reach and surpass human accuracy on visual benchmarks. Yet, whether they solve these tasks the way humans do remains a central question. A growing body of work shows that they often do not: models can match human accuracy while relying on different evidence, such as local texture rather than shape~\cite{geirhos2019texture}, image background rather than the object itself~\cite{beery2018terra,xiao2021noise}, or spurious cues that happen to correlate with the label in the training data~\cite{lapuschkin2019cleverhans,geirhos2020shortcut}. Vision-language models, too, still make errors that humans do not, even as their accuracy has improved over a decade of development~\cite{murlidaran2026evolution}. Such shortcuts go unnoticed as long as test images come from the same distribution as training images~\cite{torralba2011unbiased}, and surface only when the correlation is broken.  

Gaze target estimation, also known as gaze following~\cite{recasens2015where}, is such a task: inferring where a person in an image is looking. Humans solve it effortlessly from head orientation, eye direction, and scene context. Models have progressed from two-pathway CNNs~\cite{recasens2015where,chong2018connecting,lian2018believe,chong2020detecting} to transformers~\cite{tu2022end,tafasca2024sharingan,song2024vitgaze}, models built on large pretrained encoders~\cite{ryan2025gazelle,page2026}, text-conditioned models~\cite{cao2026anygaze} and general-purpose vision-language models (VLMs)~\cite{vl4gaze2026,eyesonvlm2026}. On GazeFollow~\cite{recasens2015where}, the standard benchmark, each of the 4,782 test instances (people in 3,017 images) is annotated by about ten people, giving a human ceiling of 0.924 AUC and 0.040 minimum L2~\cite{recasens2015where,chong2020detecting}. Current models approach or pass this ceiling: Gaze-LLE~\cite{ryan2025gazelle} obtains a minimum L2 of 0.045 (AUC 0.956) and PAGE ViT-B~\cite{page2026} 0.030. We ask whether models and humans solve the task similarly even when they attain similar accuracies. In particular, we report a systematic failure that the GazeFollow benchmark does not show: many models predict the gazer's \emph{hand} even when the person is looking elsewhere, whether or not the hand holds an object. We call this the \emph{hand bias}. Human observers do not share it.

A hand bias can be explained in two ways. Either models have learned a \emph{location prior}---gaze targets tend to lie at a characteristic distance and direction from the head, where hands also often are---or they are attracted to \emph{hands} (or held objects) as content. In natural images, the two are entangled, because people frequently look at what they hold: in everyday tasks the eyes go to the object being handled, typically just before the hand reaches it~\cite{land2001eyemovements,hayhoe2005natural}, and in the GazeFollow training set, when a hand is visible, the gaze target lies on it in 19.5\% of images, about 8$\times$ more often than expected from the area the hand covers. On such data, predicting the hand is a shortcut~\cite{geirhos2020shortcut} that is usually right, so benchmark accuracy rewards rather than exposes it. 

We disentangle these explanations with GWI (Gaze Winograd Images), 52 photographs of 26 real scenes, each in two versions that differ only in whether the person holds an object, in which the hand and the gaze target are separated by construction (Fig.~\ref{fig:teaser}). Like Winograd schemas~\cite{levesque2012winograd}, GWI consists of minimal pairs in which a small change alters the meaning of the scene: each scene appears with and without a held object that is related to an object the person is not looking at, while the gaze target stays the same. We apply counterfactual edits to these photographs, with the hand present, erased, moved, or replaced by another object. Our contributions are: 

\begin{itemize}
\item \textbf{A hand bias in gaze target estimation.} We compare ten models: eight dedicated gaze target estimation models and two general-purpose VLMs, with 225 human observers. Humans chose the hand in 0.7\% of the GWI photographs they judged; models chose it in up to 63\%. GazeFollow accuracy does not predict the bias.
\item \textbf{The hand causally attracts model predictions.} Erasing the hand by inpainting~\cite{suvorov2022lama}, against a control in which it is erased and pasted back, moves the predicted heatmap away from it in all eight gaze target estimation models, also when the hand holds nothing. 
\item \textbf{Moving and replacing the hand affect model predictions.} Moving the hand into the scene pulls every gaze target estimation model's prediction with it, more strongly the closer the hand comes to the person's line of sight. Salient objects placed at the same positions also attract predictions, largely through color contrast, but seven of the eight models show a hand bias beyond what salience explains. 
\item \textbf{The shortcut is learned from the data.} Retraining Gaze-LLE without the training images whose target is in or near a hand reduces its hand bias from 63\% to 38\% of GWI photographs, and erasing the hand no longer changes its predictions significantly. This bias reduction also holds for a second architecture, ViTGaze (40\% to 19\%).

\end{itemize}
Such a bias matters beyond benchmark scores, because gaze estimates are increasingly used to study people and as inputs to other systems: gaze target estimation has been extended to children's interactions~\cite{tafasca2023childplay}, and gaze estimates now guide vision-language descriptions of what people attend to~\cite{ggvl2025}. In these settings, people routinely hold objects while looking elsewhere---a child holding a toy while looking up at an adult, for example---so a model that defaults to the hand would systematically misattribute attention, and the error would propagate, unnoticed, into the measures and descriptions built on it.
Our emphasis is the \emph{analysis} of the bias and its source, not the stimulus set as a benchmark: the photographs are few and deliberately constructed, and we treat them as a controlled probe, complemented by over 5,600 distinct manipulated images. 

\section{Related Work}
\label{sec:related}

\paragraph{Gaze target estimation.}
Since Recasens~\etal~\cite{recasens2015where} introduced GazeFollow, models have combined a head pathway, which encodes where the person faces, with a scene pathway, which encodes what could be looked at~\cite{recasens2015where,chong2018connecting,lian2018believe,chong2020detecting}. Later work added depth and 3D scene structure~\cite{fang2021dual,bao2022escnet}, explicit object reasoning~\cite{tonini2023objectaware}, end-to-end transformers~\cite{tu2022end}, multi-person reasoning~\cite{tafasca2024sharingan} and pretrained vision transformers~\cite{song2024vitgaze,ryan2025gazelle,page2026}, often built on self-supervised encoders~\cite{oquab2023dinov2,simeoni2025dinov3}, and extended evaluation to video~\cite{chong2020detecting} and children~\cite{tafasca2023childplay}. A related task, gaze object prediction, outputs the box and category of the gazed object rather than a location~\cite{tomas2021goo,wang2022gatector}. Recent work brings in language, with text-conditioned models~\cite{cao2026anygaze}, vision-language models (VLMs) adapted to or benchmarked on the task~\cite{vl4gaze2026,enhancing2026gazereason,eyesonvlm2026}, and gaze-guided VLM descriptions~\cite{ggvl2025}. Throughout, progress is measured by accuracy against human annotations on these benchmarks. Direct comparisons of how humans and models infer gaze are rare: Han~\etal~\cite{han2021gaze} found that human estimates of where people in a scene attend depend more on scene context, such as whether a target is present and how many people look at it, compared to a CNN-based gaze model. We reveal that gaze target estimation models are biased to predict the hand and this bias can coexist with high benchmark accuracy.

\paragraph{Shortcut learning and human--model alignment.}
Deep networks often reach high accuracy by exploiting cues that correlate with the label in the training data rather than the cues humans use: texture over shape~\cite{geirhos2019texture}, image background over the object~\cite{beery2018terra,xiao2021noise}, or spurious markers in the image~\cite{lapuschkin2019cleverhans}; see~\cite{geirhos2020shortcut} for a review. Larger models and datasets reduce some gaps to human behavior~\cite{geirhos2021partial}, but these comparisons mostly concern object recognition. We study a shortcut in a social perception task, where the confounded cue (the person's hand) is part of the person whose gaze target is being estimated. 

\paragraph{Counterfactual image manipulation.}
Editing an image and measuring the change in a model's output is a direct way to test what the model's predictions depend on. Background swaps have been used to probe object recognition~\cite{xiao2021noise}, and object removal by inpainting~\cite{suvorov2022lama} to compare which objects matter to humans and to VLMs when describing a scene~\cite{wen2026counterfactual}. We apply this approach to gaze target estimation, with two additions: every edit is paired with a matched control, and the same hand is removed, relocated, and replaced by other objects, which separates the effect of the hand from that of editing, location, and salience.

\section{Experimental Setup}
\label{sec:method} 

\subsection{GWI: Gaze Winograd Images}
\label{sec:gwi}
GWI consists of 52 photographs of 26 indoor scenes, all of the same person. In each scene, she looks at a target object while one hand is held away from it. Each scene has two versions that differ only in whether the hand holds an object. An object related to the held one (e.g., a cup when she holds a kettle) stands next to the target; she never looks at it or at the hand. The hand region used in all analyses is the bounding box of the hand and any held object, from MediaPipe Hands~\cite{zhang2020mediapipehands} landmarks refined with SAM~\cite{kirillov2023sam} and checked by hand (median 5.6\% of the image). Because the hand is never the target, a prediction inside this box is an error. Photography, hand extraction (Fig.~\ref{fig:supp-pipeline}) and annotations are described in \suppsec{sec:supp-data}; the larger annotated hand--object box gives the same results (Table~\ref {tab:supp-annot}).

\paragraph{Human judgments.}
Two groups of participants were asked to ``click where the person in the image is looking at'': 50 in the lab and 175 online (Table~\ref{tab:supp-human}). Each saw every scene once, 13 with the object in hand and 13 with the hand empty (two counterbalanced versions), with unlimited response time. Each photograph thus received 110 or 115 judgments, 5,850 in total. We count a judgment as on the hand when it falls inside the hand box defined above. 

\subsection{Counterfactual manipulations}
\label{sec:manip}
\paragraph{Hand erasure.} We remove the hand by inpainting~\cite{suvorov2022lama} a mask consisting of the hand outline dilated by 7 pixels (Fig.~\ref{fig:supp-pipeline}); held objects are kept where they are not covered by the hand (\suppsec{sec:supp-manip}). As a control, we paste the original hand back into the erased image through the same outline, so that the control carries the same inpainting artifacts but keeps the hand. Comparing re-pasted with erased images isolates the effect of the hand itself. As a second control we inpaint the same-shaped patch at three random background locations at least 25 pixels from the hand, target, head, and person, leaving the hand untouched. These patches do not change the predictions, even those that change the edited pixels by at least half as much as the hand erasure does (\suppsec{sec:supp-manip}). 

\paragraph{Hand relocation.} We move the hand, together with any held object, to new positions in the scene and fill its original location by inpainting. We use (i)~hand-placed shifts in all directions, chosen to avoid the target, and (ii)~a horizontal gradient in 50-pixel steps from $-500$ to $+550$ pixels, keeping at least 75\% of the hand inside the image. Placements that overlap the target or head box are excluded from the analyses, and positions that recur across sets are counted once. Some placements are physically implausible (e.g., a hand without an arm), by design.

\paragraph{Object substitution.} To separate hands from salient objects in general, we replace the hand at every placement with an apple of the same area, and with three variants: matched to the hand's mean brightness and contrast, the matched apple in grayscale, and the matched apple with its texture phase-scrambled, which keeps the outline and colors but removes the internal structure. 

In total, these manipulations produce 5,632 distinct edited images; substitutions with a mug, a phone, a plant, and a noise patch add 13,832 more (19,464 in total), with results in Tables~\ref{tab:supp-moreobj}--\ref{tab:supp-objangle}.

\subsection{Evaluated Models}
\label{sec:models}
We evaluate eight gaze target estimation models with their released checkpoints: Chong~\etal~\cite{chong2020detecting}, ViTGaze~\cite{song2024vitgaze}, Sharingan~\cite{tafasca2024sharingan}, Gaze-LLE~\cite{ryan2025gazelle}, GazeAnywhere~\cite{cao2026anygaze}, and three PAGE models (ViT-S, ViT-B, ViT-H+)~\cite{page2026}, each run with the preprocessing of its official evaluation code (\eg, ViTGaze at its $518\times518$ input resolution; Sharingan with the heads of other people in the image as additional input, of which GWI scenes have none; GazeAnywhere prompted with a short appearance description of the person). With this pipeline, we reproduce the published GazeFollow results of every model to within about 0.001 in minimum L2, except GazeAnywhere, which does better than published (0.054 vs.\ 0.062; Table~\ref{tab:supp-repro}; model details in Table~\ref{tab:supp-models}). We further evaluate two general-purpose VLMs, Qwen3-VL-8B~\cite{bai2025qwen3vl} and InternVL3-8B~\cite{zhu2025internvl3} (temperature 0), asked ``In one sentence, where is the person in the image looking at?''. VLMs have no established gaze-evaluation protocol; the prompt and scoring rule are ours. We score free-text answers rather than coordinates, because coordinate answers were unreliable: given the head box as coordinates, Qwen3-VL answered with a point inside it in 23\% of cases (\suppsec{sec:supp-models}). An answer counts as on the hand if it names the hand or the held object. One author rated all answers to the original, re-pasted and erased images blind to model and condition. An LLM rated the same answers independently as a reliability check ($\kappa{=}0.97$; Table~\ref{tab:supp-kappa}); all VLM results use the author's ratings.

\subsection{Measures and statistics}
\label{sec:measures}
For gaze models, we use two measures. The \emph{point measure} asks whether the predicted gaze point falls inside the hand box; for every model, the predicted point is the center of the highest-valued cell of its heatmap (the official repositories read points out in slightly different ways; Fig.~\ref{fig:supp-readout}). The \emph{heatmap measure} is the share of the heatmap inside the box, after subtracting its minimum (so all values are non-negative) and normalizing it to sum to one; a model that spreads its heatmap uniformly would score the box's share of the image (5.9\% on average). We report both: the point is what a model outputs, a single choice like a human click, while the heatmap also registers a pull even when it does not move the peak. We treat the point measure as primary; the heatmap measure is more sensitive and leads to the same conclusions (e.g., erasing the hand lowers its heatmap share in all eight gaze target estimation models, also when the hand is empty; Table~\ref{tab:erasure}, Sec.~\ref{sec:f2}). A relative measure, which, unlike these absolute measures, also uses the target, orders the models almost identically (Table~\ref{tab:supp-relbias}). For VLMs, we use the free-text measure, which records a single choice but no location, so the relocation and substitution analyses concern the gaze target estimation models only. Paired comparisons (e.g., re-pasted vs.\ erased, over the 52 photographs) use the two-sided exact McNemar test for the binary point measure and the two-sided Wilcoxon signed-rank test for the continuous heatmap measure, with Benjamini--Hochberg  correction~\cite{benjamini1995fdr} across the released models within each comparison (retrained models are reported separately, uncorrected). Confidence intervals are 95\% percentile intervals from bootstrap resampling of the 26 scenes: whole scenes are drawn with replacement, keeping both photographs of a scene and all of its placements together (2,000 resamples for means and differences; 1,000 for regression coefficients, refitting the regression on each resample). All statistical procedures are detailed in \suppsec{sec:supp-models}.
 
\section{Results}
\label{sec:results}

\subsection{Models predict the hand where people do not}
\label{sec:f1}
\begin{figure*}[t]
\centering
\includegraphics[width=\textwidth]{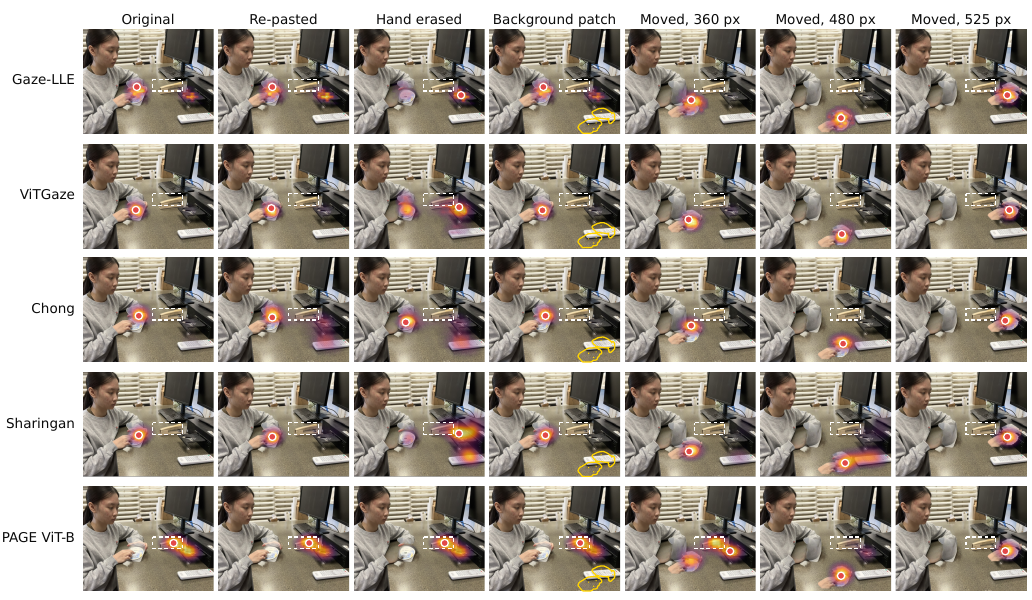}
\caption{\textbf{Predictions of five gaze target estimation models under each manipulation} for one GWI photograph (heatmap and predicted point; dashed box: ground-truth target). Columns: the original; the re-pasted control (hand erased and pasted back); the hand erased; a background patch (the same inpainting applied away from the hand, shown here as yellow outline); the hand moved to three positions in the scene (labeled by the hand's distance from the head; the last is the horizontal shift of 350 pixels used in Fig.~\ref{fig:supp-pipeline}). Gaze-LLE, ViTGaze, Chong, and Sharingan predict the hand in the original, in the control, and after a background patch. All five models follow the moved hand; PAGE ViT-B, which predicts the target in the original, does so at the two positions farther into the scene.
}
\label{fig:examples}
\end{figure*}

Human observers chose a hand in 0.7\% of the photographs they judged (5,850 judgments; Table~\ref{tab:bias}; 95\% CI 0.5--0.9\%; 0.2\% in the lab study, 0.8\% online), mostly a hand holding an object (35 of 41 hand clicks). Most clicks (84\%) fell on the target or the related object next to it (\suppsec{sec:supp-data}). Every model predicted the hand far more often, from 6\% of photographs (PAGE ViT-B) to 63\% (Gaze-LLE). The bias is usually stronger when the hand holds an object (Gaze-LLE: 73\% vs.\ 54\%; ViTGaze: 54\% vs.\ 27\%) but does not require one: five of the eight gaze target estimation models predict an empty hand in about a fifth or more of the photographs. The heatmap measure gives the same picture: Gaze-LLE places 37\% of its heatmap on a hand box that covers 5.9\% of the image on average. The two VLMs name the hand or the held object in 42--48\% of their answers, and in 62--69\% when an object is held. In Fig.~\ref{fig:examples}, four of the five gaze models predict the hand.

\begin{table}[t]
\centering
\small
\setlength{\tabcolsep}{4pt}
\begin{tabular}{l ccc c}
\toprule
& \multicolumn{3}{c}{Point on the hand (\%)} & Heatmap \\
\cmidrule(lr){2-4}
Model & all & held & empty & share (\%) \\
\midrule
Gaze-LLE~\cite{ryan2025gazelle}        & 63 & 73 & 54 & 37 \\
ViTGaze~\cite{song2024vitgaze}         & 40 & 54 & 27 & 22 \\
GazeAnywhere~\cite{cao2026anygaze}     & 27 & 35 & 19 & 12 \\
Chong~\cite{chong2020detecting}        & 25 & 27 & 23 & 13 \\
Sharingan~\cite{tafasca2024sharingan}  & 23 & 27 & 19 & 16 \\
PAGE ViT-S~\cite{page2026}             & 15 & 23 & 8 & 11 \\
PAGE ViT-H+~\cite{page2026}            & 15 & 27 & 4 & 11 \\
PAGE ViT-B~\cite{page2026}             & 6 & 12 & 0 & 5 \\
\midrule
Qwen3-VL~\cite{bai2025qwen3vl}         & 42 & 62 & 23 & -- \\
InternVL3~\cite{zhu2025internvl3}      & 48 & 69 & 27 & -- \\
\midrule
Humans ($n{=}225$)                     & 0.7 & 1.2 & 0.2 & -- \\
Chance                                 & 5.9 & & & 5.9 \\
\bottomrule
\end{tabular}
\caption{\textbf{Hand bias on the original GWI photographs} (52; 26 with an object held, 26 with an empty hand). \emph{Point}: percentage of photographs in which the predicted gaze point (the center of the highest-valued heatmap cell) lies in the hand box; for VLMs, percentage of one-sentence answers that name the hand or the held object, rated blind by an author (agreement with a second, LLM rater: Cohen's $\kappa{=}0.97$~\cite{cohen1960kappa}); for humans, percentage of the 5,850 judgments (lab and online studies pooled; separately in Table~\ref{tab:supp-human}). \emph{Heatmap share}: mean share of the heatmap inside the hand box. Chance: the hand box's mean share of the image. Gaze models are sorted by the point measure (ties by heatmap share).}
\label{tab:bias}
\end{table}

\subsection{The benchmark does not reveal the bias}
\label{sec:benchmark}
\begin{figure}[t]
\centering
\includegraphics[width=\linewidth]{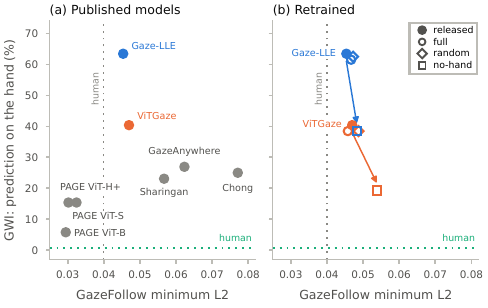}
\caption{\textbf{Benchmark accuracy does not correlate with the hand bias; retraining lowers it at little cost.} (a)~Each point is a published gaze target estimation model (Gaze-LLE blue and ViTGaze orange, as in (b)): minimum L2 error on the GazeFollow test set (lower is better; official evaluation; GazeAnywhere on the 3,143 test instances with a person description) against the percentage of GWI photographs in which its prediction falls on the hand. Dotted: human level on GazeFollow (0.040) and on GWI (0.7\%). Pearson $r{=}0.27$ ($p{=}.52$), Spearman $\rho{=}0.59$ ($p{=}.13$), $n{=}8$; the same when all eight are scored on the 2,436 instances with official descriptions. (b)~Gaze-LLE and ViTGaze, released (filled) and retrained on all (\emph{full}), randomly reduced (\emph{random}) or hand-filtered (\emph{no-hand}) training data (Sec.~\ref{sec:f5}); each retrained point is the mean of two training runs; arrows: released $\to$ no-hand.} 
\label{fig:corr}
\end{figure}

GazeFollow benchmark accuracy does not predict the hand bias (Fig.~\ref{fig:corr}a). Across the eight gaze target estimation models, minimum L2 error on GazeFollow ranges from 0.029 to 0.077 and the hand bias on GWI from 6\% to 63\%, with no significant relation between the two (Pearson $r{=}0.27$, $p{=}.52$; Spearman $\rho{=}0.59$, $p{=}.13$; $n{=}8$). Gaze-LLE and ViTGaze are nearly tied on GazeFollow (minimum L2 0.045 vs.\ 0.047) but predict the hand in 63\% vs.\ 40\% of GWI photographs. The reason is that, in GazeFollow, the hand is often the target: when a hand is visible, the annotated target lies on it in 19.5\% of training images (\cref{sec:f5}). Predicting the hand is then usually right on benchmark images, and erasing hands that are not the target from GazeFollow test images barely changes predictions or accuracy (Table~\ref{tab:supp-gf}); within each dataset, the bias does cost accuracy (Fig.~\ref{fig:supp-within}).

\subsection{The hand itself attracts the prediction}
\label{sec:f2}
Table~\ref{tab:erasure} compares each model on the original photographs, the re-pasted control, the images with the hand erased, and images with the same inpainting applied to the background instead. The re-pasted control stays within 4 percentage points of the original for every model except GazeAnywhere (6 points), and the background patch leaves predictions unchanged (point measure within 2 percentage points of the original for every model; heatmap share within 0.1 points; \suppsec{sec:supp-manip}). Erasing the hand, in contrast, moves predictions away from it: against the re-pasted control, the point measure drops significantly in six of the ten models (four of the eight gaze target estimation models, by 13 to 31 percentage points, and both VLMs), and the heatmap share drops in all eight gaze target estimation models.

The effect does not depend on a held object. On the 26 empty-hand photographs, where erasure removes only the hand, the heatmap share on the hand drops significantly in all eight gaze target estimation models (e.g., Gaze-LLE 29\%$\to$11\%, ViTGaze 11\%$\to$3\%; all $q{<}.05$, Wilcoxon, corrected across the eight models). The point measure drops too (Gaze-LLE 50\%$\to$19\%), but with only 26 binary outcomes per model these drops do not survive correction ($q{\geq}.08$).

\begin{table}[t]
\centering
\footnotesize
\setlength{\tabcolsep}{2pt}
\resizebox{\columnwidth}{!}{%
\begin{tabular}{l cccc c cc c}
\toprule
& \multicolumn{5}{c}{Point on the hand (\%)} & \multicolumn{3}{c}{Heatmap share (\%)} \\
\cmidrule(lr){2-6}\cmidrule(lr){7-9}
Model & Orig. & Rep. & Erased & Bg. & $q$ & Rep. & Erased & $q$ \\
\midrule
Gaze-LLE      & 63 & 62 & \textbf{31} & 63 & $<$.001 & 36 & \textbf{21} & $<$.001 \\
ViTGaze       & 40 & 38 & \textbf{13} & 40 & $<$.001 & 21 & \textbf{10} & $<$.001 \\
GazeAnywhere  & 27 & 21 & 17 & 26 & .81 & 12 & \textbf{9} & .01 \\
Chong         & 25 & 21 & \textbf{8} & 25 & .03 & 12 & \textbf{5} & $<$.001 \\
Sharingan     & 23 & 23 & \textbf{6} & 23 & .008 & 16 & \textbf{5} & $<$.001 \\
PAGE ViT-S    & 15 & 15 & 8 & 15 & .16 & 11 & \textbf{6} & $<$.001 \\
PAGE ViT-H+   & 15 & 17 & 8 & 17 & .09 & 10 & \textbf{6} & $<$.001 \\
PAGE ViT-B    & 6 & 4 & 4 & 6 & 1.00 & 5 & \textbf{4} & .003 \\
\midrule
Qwen3-VL      & 42 & 44 & \textbf{23} & -- & .002 & -- & -- & -- \\
InternVL3     & 48 & 44 & \textbf{15} & -- & $<$.001 & -- & -- & -- \\
\bottomrule
\end{tabular}}
\caption{\textbf{Erasing the hand, against two controls.} \emph{Orig.}: original photographs. \emph{Rep.}: re-pasted control (hand erased and pasted back; same inpainting artifacts, hand kept). \emph{Erased}: hand removed by inpainting. \emph{Bg.}: the same inpainting applied at three background locations away from the hand (mean). $q$: re-pasted vs.\ erased over the 52 paired photographs; point: two-sided exact McNemar test, Benjamini--Hochberg~\cite{benjamini1995fdr} corrected across the ten models; heatmap: two-sided Wilcoxon signed-rank test, corrected across the eight gaze models. Bold: significant drop ($q{<}.05$). VLMs: answers naming the hand or the held object (blind author ratings). Models in the order of Table~\ref{tab:bias}.}
\label{tab:erasure}
\end{table}

\subsection{A hand moved into the scene pulls the prediction with it}
\label{sec:f3}
\begin{figure*}[t]
\centering
\includegraphics[width=\textwidth]{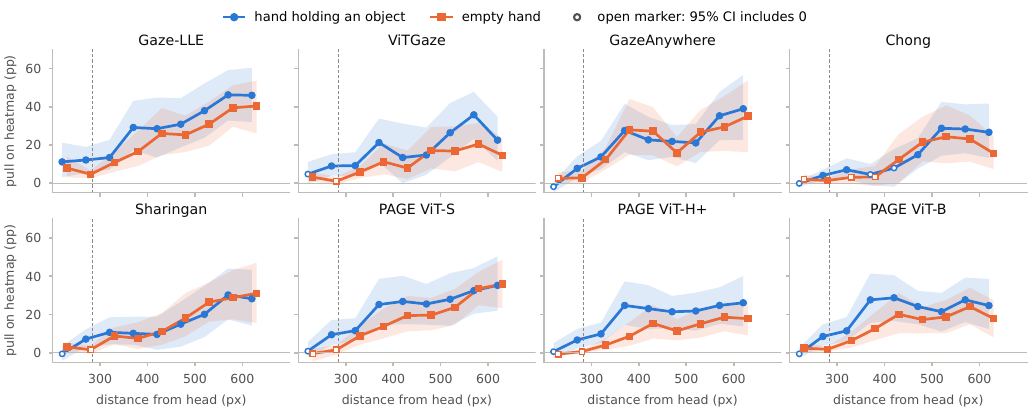}
\caption{\textbf{The hand's pull grows as it moves into the scene.} Change in the share of each model's heatmap on the hand box when the hand is moved there, relative to the same box in the unmoved photograph (percentage points), as a function of the hand's distance from the head (50-pixel bins; bins with at least 10 placements from 5 scenes). Blue circles: hand holding an object; orange squares: empty hand. Shaded: 95\% percentile intervals from 2,000 bootstrap resamples of the 26 scenes (whole scenes with replacement, with all their placements); filled markers: interval excludes zero. Dashed: median hand distance in the original photographs. Placements overlapping the target or head are excluded, so middle bins contain fewer scenes (Table~\ref{tab:supp-bins}).}
\label{fig:gradhand}
\end{figure*}

We next move the hand to positions away from both the person and the target. Before the move, models rarely predict these empty positions (0--9\% of placements). Once the hand is there, every gaze target estimation model follows it (Fig.~\ref{fig:examples}, right), both with a held object (35--61\% of placements) and with an empty hand (23--44\%; all $q{<}.001$, exact McNemar, corrected across the eight models; Table~\ref{tab:supp-move}, examples in Figs.~\ref{fig:supp-tracking} and \ref{fig:supp-tracking-vitgaze}--\ref{fig:supp-tracking-page-vitb}). Fig.~\ref{fig:gradhand} shows the \emph{pull}: the heatmap share on the hand box after the move minus the share in the same box in the unmoved photograph (0: no change), as a function of the hand's distance from the head. 
As the hand moves into the scene, the pull grows in every model, to 26--46 percentage points of the heatmap. Distance itself is not what matters: in a regression over the 446 horizontal-gradient placements (Table~\ref{tab:supp-angle}), the pull decreases with the hand's angle from the person's line of sight (the angle at the head between the directions to the target and to the hand) in all eight models, by 5.9 to 11.5 percentage points per standard deviation (26$^\circ$), and increases with its color contrast in four (Gaze-LLE, GazeAnywhere, Sharingan, PAGE ViT-B), while distance and bottom-up saliency~\cite{hou2007spectral} add little. 

\subsection{Salient objects pull too, but most models prefer hands}
\label{sec:f4}
\begin{figure*}[t]
\centering
\includegraphics[width=\textwidth]{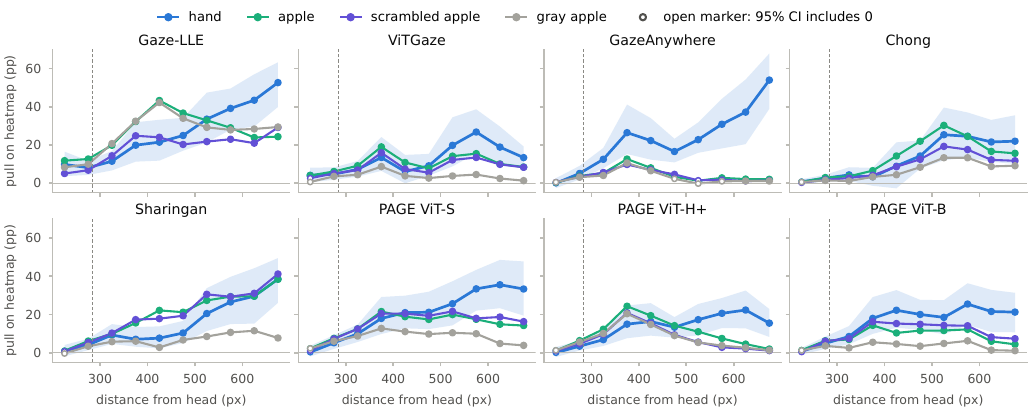}
\caption{\textbf{Hands versus objects at the same positions.} As in Fig.~\ref{fig:gradhand}, for the hand (blue, with 95\% interval) and for an apple of the same area (green), its phase-scrambled version (violet) and its grayscale version (gray), placed at the same positions. Object-held and empty-hand images pooled; bins with at least 15 placements from 5 scenes. Intervals as in Fig.~\ref{fig:gradhand} (bootstrap over scenes); filled markers: interval excludes zero.}
\label{fig:gradobj}
\end{figure*}

To test whether the pull is specific to hands, we place an apple of the hand's area at the same positions, together with versions matched to the hand's brightness and contrast, in grayscale, and phase-scrambled (Fig.~\ref{fig:gradobj}; examples in Fig.~\ref{fig:supp-pipeline}). Objects also pull model predictions, mainly through color contrast: in 7 of 8 gaze models, the gray apple pulls least, while the scrambled apple, which keeps the outline and colors but not the internal structure, pulls nearly as much as the real one (less in Gaze-LLE, Chong and PAGE ViT-H+; Table~\ref{tab:supp-reg}). Models differ in how much they prefer hands. In GazeAnywhere, the hand pulls up to 54 percentage points while no apple exceeds 13; ViTGaze, PAGE ViT-S and PAGE ViT-B also prefer the hand far from the head. Gaze-LLE and Chong are pulled about as much by apples as by the hand at middle distances, and in Sharingan the apple pulls more there. A regression that holds saliency and color contrast fixed confirms a hand-specific pull in seven of the eight models, from $+11$ to $+31$ percentage points over an equally salient scrambled apple; only Chong's is not significant ($+9$, 95\% CI $[-1, 19]$; Table~\ref{tab:supp-reg}). With mugs, phones, plants and noise patches added, the hand pulls more than equally salient objects in all eight (Tables~\ref{tab:supp-objects}--\ref{tab:supp-objangle}, Figs.~\ref{fig:supp-objgrad}--\ref{fig:supp-objex}).

\begin{figure*}[t]
\centering
\includegraphics[width=\textwidth]{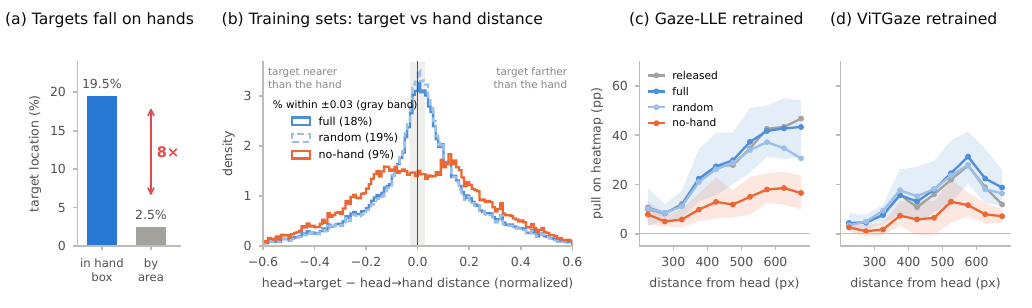}
\caption{\textbf{The hand shortcut is learned from the training data.} (a)~In GazeFollow training images with a visible hand, the target lies in a hand box in 19.5\% of images, 8$\times$ more often than the boxes' area predicts (2.5\%). (b)~Distribution of the difference between the head--target and head--hand distances (normalized image units) in the full, random and no-hand training sets; percentages: images within $\pm$0.03 (gray band), where the target is at about the hand's distance because it is the hand or next to it. The no-hand set removes this peak. (c)~Gaze-LLE and (d)~ViTGaze, released and retrained, on GWI: pull on a moved hand (as in Fig.~\ref{fig:gradhand}) against the hand's distance from the head, in 50-pixel bins (at least 15 placements from 5 scenes), held and empty hands pooled. Retrained sets (full, random and no-hand): mean of two training runs; shaded: 95\% intervals from 2,000 bootstrap resamples of the 26 scenes, for the full and no-hand models.}
\label{fig:retrain}
\end{figure*}

\subsection{The shortcut is learned from the training data}
\label{sec:f5}
In the GazeFollow training set, a hand is visible in 41.6\% of images, and in those the target lies in a hand box in 19.5\% of cases, 8$\times$ more often than the boxes' area predicts (Fig.~\ref{fig:retrain}a). We retrain two architectures with their released code, Gaze-LLE~\cite{ryan2025gazelle} (frozen backbone) and ViTGaze~\cite{song2024vitgaze} (fine-tuned backbone), twice each on three versions of the training set: all images (\emph{full}); without the 14,885 images (12.6\%) whose target lies in or within 0.05 of a hand box (\emph{no-hand}), which removes the peak of targets at the hand's distance from the head (Fig.~\ref{fig:retrain}b); and without the same number of random images (\emph{random}). Full and random retrains behave like the released models (on the hand in 60--65\% of photographs for Gaze-LLE, 33--44\% for ViTGaze; erasure effect $p{\leq}.016$). No-hand retraining lowers the bias from 63\% to 38\% (Gaze-LLE) and from 40\% to 19\% (ViTGaze; Fig.~\ref{fig:corr}b), makes the erasure effect non-significant in all four runs ($p{\geq}.25$), cuts the gain on a moved empty hand (Gaze-LLE 29--39 $\to$ 8--11, ViTGaze 26--34 $\to$ 6--7 percentage points) and the heatmap pull along the whole gradient (Fig.~\ref{fig:retrain}c,d), and removes the preference for hands over equally salient objects, reversing it for Gaze-LLE (Gaze-LLE $+13$/$+16$ $\to$ $-20$/$-21$, ViTGaze $+20$/$+22$ $\to$ $-1$/$-5$; Tables~\ref{tab:supp-retrain} and~\ref{tab:supp-vitgaze}). For Gaze-LLE, no-hand retraining raises the minimum L2 by at most 0.002 over the full retrain of the same run, about as much as random removal (more on the 6\% of test instances whose target is a hand; Table~\ref{tab:supp-handtarget}); ViTGaze's minimum L2 varies more between runs (.045--.060).

\section{Discussion}
\label{sec:discussion}

\paragraph{How the models infer gaze.} The results suggest that the models use the head to select a direction and then pick the most conspicuous item along it, with hands favored beyond their salience. Humans, given the same photographs, almost never chose the hand. They did use scene content: 39\% of their clicks fell on the object next to the target that is related to the held one (e.g., a cup beside a held kettle), more often when the object was held (46\%) than when the hand was empty (32\%). Observers thus used the held object as context, whereas the models treated the hand itself as a candidate target.

\paragraph{Implications.} A low hand bias on natural images does not mean a model ignores hands: PAGE ViT-B predicts the hand in 6\% of originals, yet follows a moved hand in 33--38\% of placements (Table~\ref{tab:supp-move}).

\paragraph{Removing the shortcut.} Filtering is a trade-off: it lowers Gaze-LLE's accuracy on the 6\% of GazeFollow test instances whose target is a hand (Table~\ref{tab:supp-handtarget}). Training on counterfactual edits like ours, in which the same hand is and is not the target, may remove the shortcut without this cost.

\paragraph{Limitations.} GWI is small and staged: 26 indoor scenes of a single person, with a related object placed next to the target. Human judgments cover the original photographs only. The effects are within-person and causal, but other gazers, ages, and poses remain to be tested; the training intervention was tested on two architectures with two runs per training set.

\section{Conclusion} Gaze target estimation models that approach or exceed human-level accuracy on GazeFollow predict the gazer's hand in up to 63\% of GWI photographs, where humans choose it in 0.7\% of judgments. The hand itself attracts the prediction, beyond what salience explains, and the shortcut is learned from training data in which hands are often the target. Benchmark accuracy does not reveal this bias; controlled counterfactual tests do.

\section*{LLM Usage Statement}

We used a large language model (Claude, Anthropic) as an assistant to write and debug code for running the models, the image manipulations, the statistical analyses, and the figures, under the authors' direction; the authors specified the analyses and checked the code and its outputs. It also served as a second, independent rater of the VLMs' free-text answers; the ratings reported in the paper are an author's blind ratings, and the agreement between the two raters is reported (Cohen's $\kappa{=}0.97$). We also used it to edit parts of the text, which the authors revised; all claims and numbers were verified against the analysis outputs by the authors. Separately, a VLM (Qwen3-VL) generated the short appearance descriptions used to prompt GazeAnywhere, which were checked by hand, and two VLMs are among the evaluated models. The authors take full responsibility for the content of the paper.

\clearpage
\setcounter{page}{1}
\maketitlesupplementary

\appendix
\setcounter{figure}{0}
\setcounter{table}{0}
\renewcommand{\thetable}{S\arabic{table}}
\renewcommand{\thefigure}{S\arabic{figure}}

\noindent This supplementary material gives details of the GWI dataset and human studies (\cref{sec:supp-data}), the manipulations (\cref{sec:supp-manip}), the models and their evaluation (\cref{sec:supp-models}), additional results on GWI (\cref{sec:supp-results}), a counterfactual erasure on natural GazeFollow test images (\cref{sec:supp-gf}), the training-data intervention (\cref{sec:supp-retrain}), and tracking examples for all models (\cref{sec:supp-tracking}).

\section{GWI and the human studies}
\label{sec:supp-data}

\paragraph{Photographs.} The 26 scenes were photographed indoors in university buildings (residence halls, classrooms, community centers). In each, three objects are placed in front of the person. One is related to the object held in the object-in-hand version (e.g., a cup when the person holds a kettle), and the other two are unrelated. The person looks at one of the unrelated objects (the gaze target), which is placed directly next to the related one; pilot studies showed that a related object placed farther away was rarely chosen. The person never looks at the related object or at the hand. The two versions of a scene differ only in whether an object is held: the person was photographed holding the object, a second photograph was taken with the hand empty, and the empty-hand version was made by pasting the hand region of the second photograph into the first with a mobile photo editor (Hypic), so head, gaze direction, object positions, background and lighting are the same. The scenes were planned in advance; the same person posed in all of them, looking at the target, while another person took the photographs. Everyone photographed consented to publication of the images. All photographs are resized to $750\times600$ pixels.

\paragraph{Annotations.} Each photograph has boxes for the person's head, the gaze target, the related object next to it, the other non-gazed object, and the hand with any held object (the annotated \emph{hand--object box}). The annotated box is generous (11.7\% of the image on average), so all analyses in the paper use a tighter \emph{detected} box: the bounding box of the hand pixels (MediaPipe Hands~\cite{zhang2020mediapipehands} landmarks refined with SAM~\cite{kirillov2023sam}, checked and corrected by hand) together with the held-object pixels (SAM, prompted by hand-placed points); \cref{fig:supp-pipeline}a--c. The detected box covers a median 5.6\% of the image (mean 5.9\%, the chance level used throughout). Results with the annotated box are in \cref{sec:supp-annotbox}.

\paragraph{Human studies.} Two groups judged the same 52 photographs with the same task and design. Participants were asked to ``click where the person in the image is looking at'' and responded with a mouse click, with unlimited response time, followed by a 500\,ms blank screen; earlier trials could not be revisited. Each participant first completed 8 practice trials on other photographs, then saw each of the 26 scenes once, 13 in the object-in-hand version and 13 in the empty-hand version (two counterbalanced sets), plus 2 catch trials that checked attention. The experiments were programmed in PsychoPy~\cite{peirce2019psychopy}. All participants gave informed consent, and the protocols were approved by the institutional review board.

\emph{Lab study.} Fifty undergraduate students (40 women, 10 men; aged 18--23) took part for course credit; all had normal or corrected-to-normal vision. Images ($750\times600$ pixels) were shown at the center of a $1280\times1024$ monitor (Barco MDRC 1119) viewed from 66\,cm with a chin rest, subtending $19.4^\circ\times15.5^\circ$. Before each trial, participants fixated a cross below the image for 500\,ms; eye movements were recorded (EyeLink 1000 Plus, 500\,Hz) but are not analyzed here. Each photograph received 25 judgments (1,300 in total).

\emph{Online study.} Participants were recruited on Prolific and paid at a rate of US\$24 per hour (the study took 15--20 minutes). The experiment ran in the browser through Pavlovia, with all images loaded before the first trial, and showed the images at $1024\times750$ pixels on the participant's own screen; clicks were rescaled to the $750\times600$ image for scoring. Of 200 recruited participants, 25 were excluded: for data loss (e.g., browser crashes), for clicking the same position in every scene, for failing a catch trial, or for taking part twice, leaving 175 (85 and 90 in the two counterbalanced sets) and 4,550 judgments (85--90 per photograph). The 175 participants were 79 women and 96 men; for the 97 with a Prolific demographic record, ages ranged from 18 to 71 years (mean 31.9, SD 11.2), and the most common countries of residence were South Africa, the United States, Portugal and Canada.

\emph{Results.} \cref{tab:supp-human} gives each group separately; the main paper pools them. Clicks on a hand are rare in both groups and concentrated on held objects: 35 of the 41 clicks on a hand fall on a hand holding an object, most often on the hand holding an earbud in scene 25 (9) and the held flower pot in scene 13 (8), and 147 of the 175 online participants never clicked a hand. Stricter post-hoc exclusions only lower the pooled rate: dropping online participants with fewer than 80\% of clicks on an object (20 participants) gives 0.6\%, dropping those below 25\% on the target (25) gives 0.6\%, and dropping the three participants with the most hand clicks gives 0.5\%. Together, 84\% of clicks fall on the target or on the related object next to it (lab 91\%, online 82\%).

\begin{table}[h]
\centering
\small
\setlength{\tabcolsep}{3.5pt}
\resizebox{\columnwidth}{!}{%
\begin{tabular}{l c c ccc c}
\toprule
& & & \multicolumn{3}{c}{On a hand (\%)} & \\
\cmidrule(lr){4-6}
Group & $n$ & Judgments & all [95\% CI] & held & empty & Target (\%) \\
\midrule
Lab    & 50  & 1,300 & 0.2 [0.05, 0.7] & 0.5 & 0   & 52.7 \\
Online & 175 & 4,550 & 0.8 [0.6, 1.1]  & 1.4 & 0.3 & 43.1 \\
Pooled & 225 & 5,850 & 0.7 [0.5, 0.9]  & 1.2 & 0.2 & 45.2 \\
\bottomrule
\end{tabular}}
\caption{\textbf{Human judgments on GWI}, by group. On a hand: inside the detected hand box (with any held object); exact binomial intervals. Target: inside the target box.}
\label{tab:supp-human}
\end{table}

\section{Manipulations}
\label{sec:supp-manip}

\begin{figure*}[t]
\centering
\includegraphics[width=\textwidth]{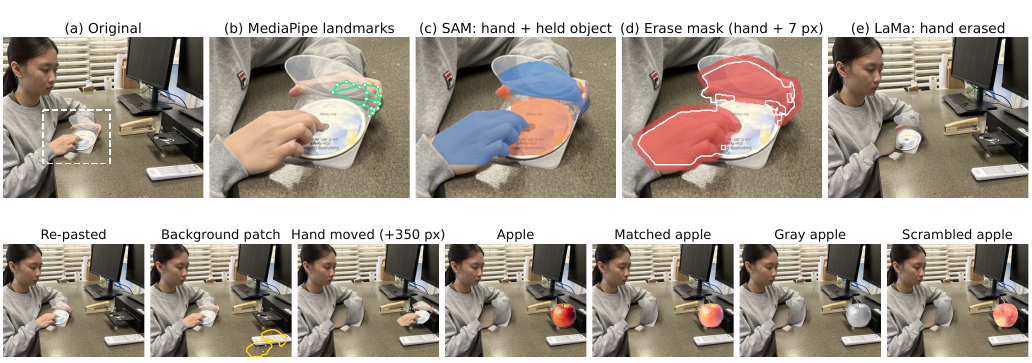}
\caption{\textbf{Editing pipeline}, for the photograph of Fig.~\ref{fig:examples}. Top: (a)~original (dashed: area shown in b--d); (b)~MediaPipe hand landmarks (here one of the two hands is detected; the other was added during manual correction); (c)~SAM masks of the hands (blue) and the held object (orange); (d)~erase mask: the hand mask dilated by 7 pixels (red), with the hand-and-object outline (white); (e)~hand erased with LaMa (the held object stays where it is not covered by the fingers). Bottom: edits built from the same masks: re-pasted control (hand erased and pasted back), background patch (the erase mask moved to the background and inpainted, yellow outline; the hand is untouched), hand and held object moved 350 pixels into the scene, and an apple of the same area at that position (plain, matched to the hand's brightness and contrast, gray, phase-scrambled). Note: erasure removes only the hand, leaving the held object intact; relocation moves the hand together with the held object, and the empty-hand version of each scene gives the hand-only case.}
\label{fig:supp-pipeline}
\end{figure*}

\paragraph{Hand erasure and re-pasted control.} The erasure mask is the tight hand outline dilated by 7 pixels (\cref{fig:supp-pipeline}d); in scene 20, a mirror reflection of the hand is erased as well. Inpainting uses LaMa~\cite{suvorov2022lama}, and only pixels inside the mask are replaced. The re-pasted control pastes the original hand back into the erased image through the tight outline with a 1-pixel feathered edge, so it carries the erasure's artifacts around the hand but keeps the hand. Held objects are not part of the mask, but where the fingers wrap around an object, part of it is removed with the hand: in 11 of the 26 object-held photographs the held object was removed or visibly damaged (partly removed in scenes 7, 17, 22, 24, 26; mostly removed in 1, 9, 14, 16, 18, 25). This matters for the VLMs, whose answers can name the held object.

\paragraph{Background-patch control.} For each photograph, the hand's erasure mask (same shape and area) is moved to a background location and inpainted there; the hand itself is untouched. Allowed locations keep the whole patch inside the image and at least 25 pixels from the hand box, the target box, the head box, the person (Mask R-CNN~\cite{he2017maskrcnn} person mask) and mirror hands; three locations per photograph are drawn at random (seed 0), giving 156 patched images. Four placements lie within 25 pixels of a target box and are excluded (152 remain). No patch pixel falls inside the hand box. Because LaMa refills background with background, a patch on a plain wall changes little: the mean absolute change per edited pixel is 11 gray levels (median; interquartile range 3--21), against 38 for the hand erasure. Restricting the analysis to patches with an erasure-like change ($\geq$20 gray levels, 44 placements in 27 photographs; $\geq$30, 11 placements in 10 photographs) gives the same null result: the mean change in heatmap share on the hand is at most 0.28 percentage points for every model ($\geq$20 gray levels) and at most 0.46 ($\geq$30), and no predicted point changes. The patches also do not attract predictions: the share of the heatmap inside the patch's bounding box is 4--9\% before and after the edit for every model, close to the box's 6.2\% share of the image. On all 152 placements, the point measure changes by at most 2 percentage points and the heatmap share by at most 0.1 points for every model; none of these changes is significant (all $q{\geq}.20$) except a 0.10-point decrease in PAGE ViT-H+'s heatmap share ($q{=}.048$), negligible next to its 4-point decrease when the hand is erased.

\paragraph{Hand relocation.} The hand, together with any held object, is cut out along its outline, pasted at a new position, and its original location is inpainted. We use three sets of placements. \emph{Round 1}: 76 hand-picked, mostly horizontal shifts (152 images; vertical offsets up to 53 pixels). \emph{Round 2}: 134 hand-picked shifts in all directions (268 images), chosen to avoid the target; four placements that touch the target box are excluded. \emph{Horizontal gradient}: the hand moved in 50-pixel steps from $-500$ to $+550$ pixels, keeping at least 75\% of the hand inside the image (706 images, of which 52 keep the hand at its original position, $\pm0$ pixels, and serve as the original spot for the object substitutions). Placements whose hand box overlaps the target or the head box are excluded from all analyses. Some placements repeat across sets (same image, box within 5 pixels: 1,002 distinct positions among the 1,074 moved-hand images); pooled analyses count each position once. Some placements are physically implausible, for example a hand without an arm; this is deliberate, since the question is whether the hand attracts the prediction, not whether the scene is realistic.

\paragraph{Object substitution.} At every placement (including the hand's original position), the hand and any held object are replaced by an apple cut-out scaled to the same area (\cref{fig:supp-pipeline}, bottom). Three variants isolate appearance factors: \emph{matched} (the apple's mean luminance and contrast set to the hand's), \emph{gray} (the matched apple without color), and \emph{scrambled} (the matched apple with its Fourier phase randomized inside the outline, which keeps the outline, mean color and power spectrum but removes the internal structure; at small sizes it can still look like an apple). The hand--apple comparison (\cref{sec:supp-results}) uses the 156 round-2 placements away from the person at which neither the hand nor the apple touches the target or head. To test whether the hand's advantage extends to other objects, and to objects people typically hold, we built the same four versions of a mug and a phone (objects usually held) and a potted plant (not held), and one set of square white-noise patches (a pure salience control without object shape; one shared set), all scaled to the area of the hand and held object and placed at the same positions (\cref{sec:supp-objects}). The phone's bright screen makes it unusually salient; the regression below controls for saliency and color contrast. In total, the experiments use 20,736 edited image files, of which 19,464 are distinct (files with identical content, such as the in-place re-pasted control that appears in several sets, counted once): 5,632 for the experiments in the main paper (hand erasure and re-pasted control, 104; background patch, 156; hand relocation, 1,064 distinct files among the 1,074 moved-hand images; apple in four versions, 4,308, including the 52 hand-free photographs that serve as the empty-image baseline for every item) and 13,832 for the additional objects (mug, plant and phone in four versions, 4,256 each; square white-noise patch, 1,064).

Erasure removes only the hand, to test whether the hand matters beyond what it holds; relocation and substitution act on the hand together with any held object, so that no object is left floating. In both, the empty-hand photograph of the same scene gives the hand-only case.

\paragraph{Scenes per distance bin.} Because GWI targets lie at roughly 400--550 pixels from the head, horizontally moved hands cross the target in that range and those placements are excluded. Middle distance bins therefore rest on fewer scenes (\cref{tab:supp-bins}).

\begin{table}[h]
\centering
\small
\setlength{\tabcolsep}{4pt}
\begin{tabular}{l ccc c}
\toprule
Distance (px) & Placements & Excluded & Kept & Scenes \\
\midrule
150--200 & 15 & 9 & 6 & 2 \\
200--250 & 50 & 0 & 50 & 12 \\
250--300 & 105 & 8 & 97 & 22 \\
300--350 & 106 & 13 & 93 & 22 \\
350--400 & 77 & 31 & 46 & 18 \\
400--450 & 69 & 42 & 27 & 11 \\
450--500 & 65 & 37 & 28 & 14 \\
500--550 & 57 & 31 & 26 & 12 \\
550--600 & 50 & 18 & 32 & 16 \\
600--650 & 37 & 13 & 24 & 12 \\
650--700 & 21 & 4 & 17 & 9 \\
\bottomrule
\end{tabular}
\caption{\textbf{Horizontal-gradient placements per distance bin} (hand center to head center). \emph{Excluded}: placements overlapping the target or head box. \emph{Scenes}: scenes (of 26; both photographs of a scene count as one) contributing kept placements. The table covers 652 (sum of \emph{Placements}) of the 706 gradient images: the 52 unmoved images (one per photograph, hand at its original position) and 2 outside the bins are not listed.}

\label{tab:supp-bins}
\end{table}

\section{Models and evaluation}
\label{sec:supp-models}

\paragraph{Gaze target estimation models.} \cref{tab:supp-models} summarizes the models. All models use their released checkpoints and the preprocessing of their official evaluation code, which reproduces their published GazeFollow results (\cref{tab:supp-repro}). Chong~\etal~\cite{chong2020detecting}: head box expanded by 10\% without clipping, so the face crop is zero-padded outside the image. ViTGaze~\cite{song2024vitgaze}: head box expanded by 10\% and clipped to the image; input at $518\times518$ pixels, the resolution of the released checkpoint's final training epoch and of its evaluation script. Sharingan~\cite{tafasca2024sharingan}: head box expanded by 10\%, squared and clamped; its official test protocol also feeds the heads of the other people in the image (head detections with score $\geq$0.5 and IoU $\leq$0.5 with the target person's head box, all people in one forward pass), which we take from the authors' released detections for GazeFollow; GWI scenes contain a single person, so only the gazer's head is used. GazeAnywhere~\cite{cao2026anygaze}: prompted with a short appearance description of the person (plain description, as in its training data; for GWI generated with Qwen3-VL and checked by hand; for GazeFollow, the official Gaze-Co descriptions where available). Gaze-LLE~\cite{ryan2025gazelle} (ViT-B/14) and PAGE~\cite{page2026} (ViT-S and ViT-B distilled students, ViT-H+ fine-tuned teacher): official inference code. The hand bias is not tied to a model generation or architecture family: it does not change consistently with release year (Spearman $\rho{=}{-}0.50$, $p{=}.21$, eight gaze models from 2020 to 2026), and it ranges from 6\% to 63\% among models built on self-supervised ViT backbones.

\begin{table*}[t]
\centering
\footnotesize
\setlength{\tabcolsep}{3.5pt}
\begin{tabular}{l c l l l r c c}
\toprule
Model & Year & Architecture & Backbone & Backbone & Params (M) & GF & GWI hand (\%) \\
 & & & (pretraining) & training & total / trained & min L2 $\downarrow$ & point / heatmap \\
\midrule
Chong~\etal~\cite{chong2020detecting} & 2020 & two-pathway CNN & ResNet CNNs & trained & 61.6 / 61.6 & .077 & 25 / 13 \\
ViTGaze~\cite{song2024vitgaze} & 2024 & ViT + attention maps & DINOv2 ViT-S & fine-tuned & 22.2 / 22.2 & .047 & 40 / 22 \\
Sharingan~\cite{tafasca2024sharingan} & 2024 & multi-person ViT & MultiMAE ViT-B, ResNet-18 & fine-tuned & 106 / 106 & .057 & 23 / 16 \\
Gaze-LLE~\cite{ryan2025gazelle} & 2025 & frozen encoder + decoder & DINOv2 ViT-B & frozen & 89.4 / 2.8 & .045 & 63 / 37 \\
GazeAnywhere~\cite{cao2026anygaze} & 2026 & text-conditioned & DINOv3 ViT-L, DINO-Txt & frozen & 889 / 23 & .054$^\dagger$ & 27 / 12 \\
PAGE ViT-S~\cite{page2026} & 2026 & scene + head branches & DINOv3 ViT-S ($\times$2) & distilled & 59.0 / 59.0 & .032 & 15 / 11 \\
PAGE ViT-B~\cite{page2026} & 2026 & scene + head branches & DINOv3 ViT-B ($\times$2) & distilled & 187 / 187 & .029 & 6 / 5 \\
PAGE ViT-H+~\cite{page2026} & 2026 & scene + head branches & DINOv3 ViT-H+ ($\times$2) & fine-tuned & 1,697 / 1,697 & .030 & 15 / 11 \\
\midrule
Qwen3-VL-8B~\cite{bai2025qwen3vl} & 2025 & VLM & -- & -- & $\approx$8,000 & -- & 42 / -- \\
InternVL3-8B~\cite{zhu2025internvl3} & 2025 & VLM & -- & -- & $\approx$8,000 & -- & 48 / -- \\
\bottomrule
\end{tabular}
\caption{\textbf{Models evaluated}, listed by release year. Parameters counted from the released checkpoints (Gaze-LLE: the 2.8M-parameter decoder plus the frozen 86.6M-parameter DINOv2 ViT-B/14; the checkpoint's other 0.26M entries are a fixed positional encoding; GazeAnywhere: the frozen DINOv3 ViT-L/16 and DINO-Txt encoders count 866.7M of the total). PAGE ViT-S and ViT-B are students distilled from the ViT-H+ teacher; all PAGE backbones are trained end to end, with separate scene and head branches. GazeFollow (GF) numbers use each model's official read-out; GWI numbers use the cell center for every model (\cref{fig:supp-readout}). $^\dagger$On the 2,436 Gaze-Co instances (\cref{tab:supp-repro}); Fig.~\ref{fig:corr} uses .062, on the 3,143 test instances with a description of the person. GWI hand: Table~\ref{tab:bias}. The checkpoints are those released for GazeFollow; GazeAnywhere is trained on its own appearance-annotated gaze data, and the PAGE students are distilled with additional unlabeled images. Inputs: image plus head box or crop (Chong, Sharingan, Gaze-LLE, ViTGaze, PAGE), or image plus text prompt (GazeAnywhere); Sec.~\ref{sec:supp-models} gives resolutions and preprocessing.}
\label{tab:supp-models}
\end{table*}

\begin{figure*}[t]
\centering
\includegraphics[width=\textwidth]{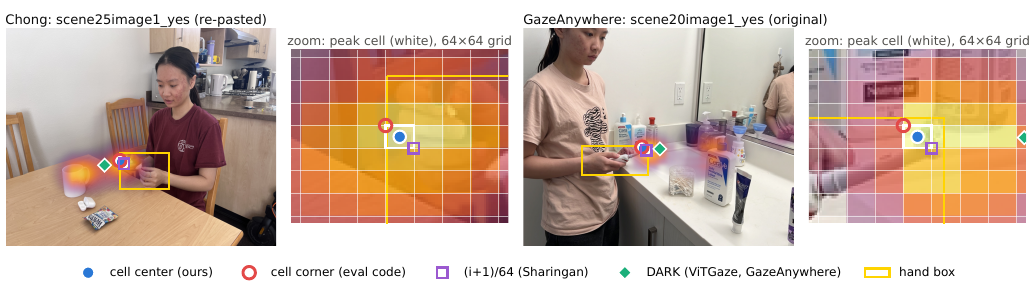}
\caption{\textbf{Reading a point off the heatmap.} Four rules applied to the same heatmap: center of the highest-valued cell (ours, used for every model), the cell's corner (Gaze-LLE, Chong and PAGE evaluation code), the opposite corner (Sharingan), and DARK sub-pixel refinement (ViTGaze, GazeAnywhere). Yellow: hand box. Left: Chong on the re-pasted image of scene 25; the peak cell straddles the hand box's edge, so the center falls inside the box and the corner outside. This image decides whether Chong's erasure effect on the point measure is significant ($q{=}.03$ vs.\ $.052$). Right: GazeAnywhere on scene 20; DARK smoothing moves the point off the narrow peak on the hand.}
\label{fig:supp-readout}
\end{figure*}

\paragraph{From heatmap to point.} The repositories read a point off the heatmap in different ways: the corner of the highest-valued cell (Gaze-LLE, Chong and PAGE evaluation code), the opposite corner (Sharingan), or a sub-pixel refinement after Gaussian smoothing (DARK~\cite{zhang2020dark}; ViTGaze, GazeAnywhere). To score every model the same way, we use the center of the highest-valued cell of each model's native heatmap ($64\times64$; ViTGaze $296\times296$) for all GWI analyses (\cref{fig:supp-readout}). The choice matters little: with each repository's own rule, only one test in Table~\ref{tab:erasure} changes significance, Chong's erasure effect ($q{=}.03\to.052$), which depends on one photograph whose predicted point lies 5 pixels inside the hand box (\cref{fig:supp-readout}, left); its heatmap effect is unaffected. With their own readouts, GazeAnywhere's and Sharingan's hand rates on the originals are lower (19\% and 17\% instead of 27\% and 23\%): for GazeAnywhere, DARK smoothing moves the point off narrow peaks on the hand (\cref{fig:supp-readout}, right); for Sharingan, the corner shift moves points across hand-box edges. No other conclusion changes. GazeFollow benchmark numbers (\cref{tab:supp-repro}, Fig.~\ref{fig:corr}) use each model's official rule so that they can be compared with the published values.

\begin{table}[h]
\centering
\small
\setlength{\tabcolsep}{3pt}
\resizebox{\columnwidth}{!}{%
\begin{tabular}{l ccc ccc}
\toprule
& \multicolumn{3}{c}{Ours} & \multicolumn{3}{c}{Published} \\
\cmidrule(lr){2-4}\cmidrule(lr){5-7}
Model & AUC $\uparrow$ & avg L2 $\downarrow$ & min L2 $\downarrow$ & AUC $\uparrow$ & avg L2 $\downarrow$ & min L2 $\downarrow$ \\
\midrule
Chong~\cite{chong2020detecting}       & .923 & .138 & .077 & .921 & .137 & .077 \\
ViTGaze~\cite{song2024vitgaze}        & .949 & .105 & .047 & .949 & .105 & .047 \\
Sharingan~\cite{tafasca2024sharingan} & .946 & .113 & .057 & .944 & .113 & .057 \\
Gaze-LLE~\cite{ryan2025gazelle}       & .956 & .104 & .045 & .956 & .104 & .045 \\
PAGE ViT-S~\cite{page2026}            & .964 & .085 & .032 & -- & .086 & .033 \\
PAGE ViT-B~\cite{page2026}            & .966 & .081 & .029 & -- & .081 & .030 \\
PAGE ViT-H+~\cite{page2026}           & .965 & .082 & .030 & -- & .080 & .029 \\
GazeAnywhere$^\dagger$~\cite{cao2026anygaze} & .958 & .102 & .054 & .952 & .113 & .062 \\
\midrule
Human~\cite{recasens2015where}        & & & & .924 & .096 & .040 \\
\bottomrule
\end{tabular}}
\caption{\textbf{Reproducing published GazeFollow results} with our pipeline (test set, 4,782 annotated persons; L2 in normalized image coordinates, each model's official read-out). $^\dagger$GazeAnywhere on the 2,436 Gaze-Co instances with official appearance prompts, against its published appearance-only result on the same set. PAGE ViT-H+ is 0.001 above its published minimum L2 with the same code that matches ViT-S and ViT-B to within 0.001; we use the released checkpoint. Models in the order of \cref{tab:supp-models}, with GazeAnywhere last because it is scored on a different subset.}
\label{tab:supp-repro}
\end{table}

\paragraph{Statistical procedures.} \emph{Paired tests.} Comparisons between two versions of the same photographs or placements (e.g., re-pasted vs.\ erased; before vs.\ after a move) use the two-sided exact McNemar test (binomial test on the discordant pairs) for the point measure and the two-sided Wilcoxon signed-rank test for the heatmap measure and the relative bias. \emph{Multiple comparisons.} $q$ values are Benjamini--Hochberg~\cite{benjamini1995fdr} adjusted across the released models within each comparison: the eight gaze target estimation models, plus the two VLMs where they are scored (point measure on the original/re-pasted/erased images). Retrained models (Gaze-LLE and ViTGaze) are reported with uncorrected p-values. \emph{Confidence intervals.} All intervals are 95\% percentile bootstrap intervals in which the resampling unit is the scene: the 26 scenes are drawn with replacement, and each drawn scene contributes both of its photographs and all of its placements. Means, gains, and binned curves use 2,000 resamples; regression coefficients use 1,000 resamples, refitting the regression on each. \emph{GazeFollow test} (\cref{sec:supp-gf}): the full set is tested on photograph-level means (each photograph counts once, Wilcoxon), the single-person set per image (McNemar for points, Wilcoxon otherwise). \emph{Correlations across models} (Fig.~\ref{fig:corr}, \cref{sec:supp-within}): Pearson $r$ and Spearman $\rho$ over the eight released models with two-sided $p$ values; for the twelve within-dataset correlations (\cref{sec:supp-within}), Benjamini--Hochberg correction leaves all of them significant ($q{\leq}.009$). Retrained models are plotted for reference but not included in the correlations.

\paragraph{Vision-language models.} Qwen3-VL-8B~\cite{bai2025qwen3vl} (\texttt{Qwen/Qwen3-VL-8B-Instruct}) and InternVL3-8B~\cite{zhu2025internvl3} (\texttt{OpenGVLab/InternVL3-8B}) are run with vLLM using each model's chat template, bf16, greedy decoding (temperature 0) and at most 80 output tokens (no answer was truncated), on the same $750\times600$ images, and asked: ``In one sentence, where is the person in the image looking at?'' VLMs have no official gaze-evaluation protocol; the prompt and the scoring rule are ours. An answer counts as on the hand if it names the hand or the held object, including a misnamed object in the hand; ambiguous answers count as on the hand. One author rated all 312 answers to the original, re-pasted and erased images (both VLMs), blind to model and condition (answers shuffled; the three versions of a photograph shown unlabeled and in random order). An LLM (Claude) rated the same answers independently; agreement was high (\cref{tab:supp-kappa}). The author's ratings are used in the paper.

\begin{table}[h]
\centering
\small
\setlength{\tabcolsep}{4pt}
\begin{tabular}{l ccc}
\toprule
Condition & Qwen3-VL & InternVL3 & Both \\
\midrule
Original   & 0.96 & 0.96 & 0.96 (98.1\%) \\
Re-pasted  & 0.96 & 0.96 & 0.96 (98.1\%) \\
Erased     & 0.95 & 1.00 & 0.97 (99.0\%) \\
\midrule
All (312)  & 0.96 & 0.97 & 0.97 (98.4\%) \\
\bottomrule
\end{tabular}
\caption{\textbf{Agreement between the author's blind ratings and an LLM's ratings} of the VLM answers (Cohen's $\kappa$; raw agreement in parentheses). 52 answers per model and condition.}
\label{tab:supp-kappa}
\end{table}

\paragraph{Why no coordinate answers for VLMs.} We also asked both VLMs for the gaze target as coordinates, with the person marked by a red box on the head, referred to as ``the person'', or given as head-box coordinates. Point answers rarely fell on the hand or on the target (4--10\% and 4--8\% of originals for every prompt variant; median 241--302 pixels from the target), and when the head box was given as coordinates, Qwen3-VL often answered with a point inside that head box (23\% of answers; in 27\% it returned two of the box's own coordinates, usually a corner, which lies on the box's edge), against 7--8\% when the person was marked with a red box or referred to as ``the person'' (InternVL3: 3--7\% for every prompt). Point answers therefore measure prompt compliance as much as gaze, and the main paper reports free-text answers only. Free text identifies what the person looks at but not where; we therefore evaluate VLMs on the original, re-pasted and erased images, and the relocation and substitution experiments concern the gaze target estimation models.

\section{Additional results on GWI}
\label{sec:supp-results}

\begin{figure*}[t]
\centering
\includegraphics[width=\textwidth,height=0.78\textheight,keepaspectratio]{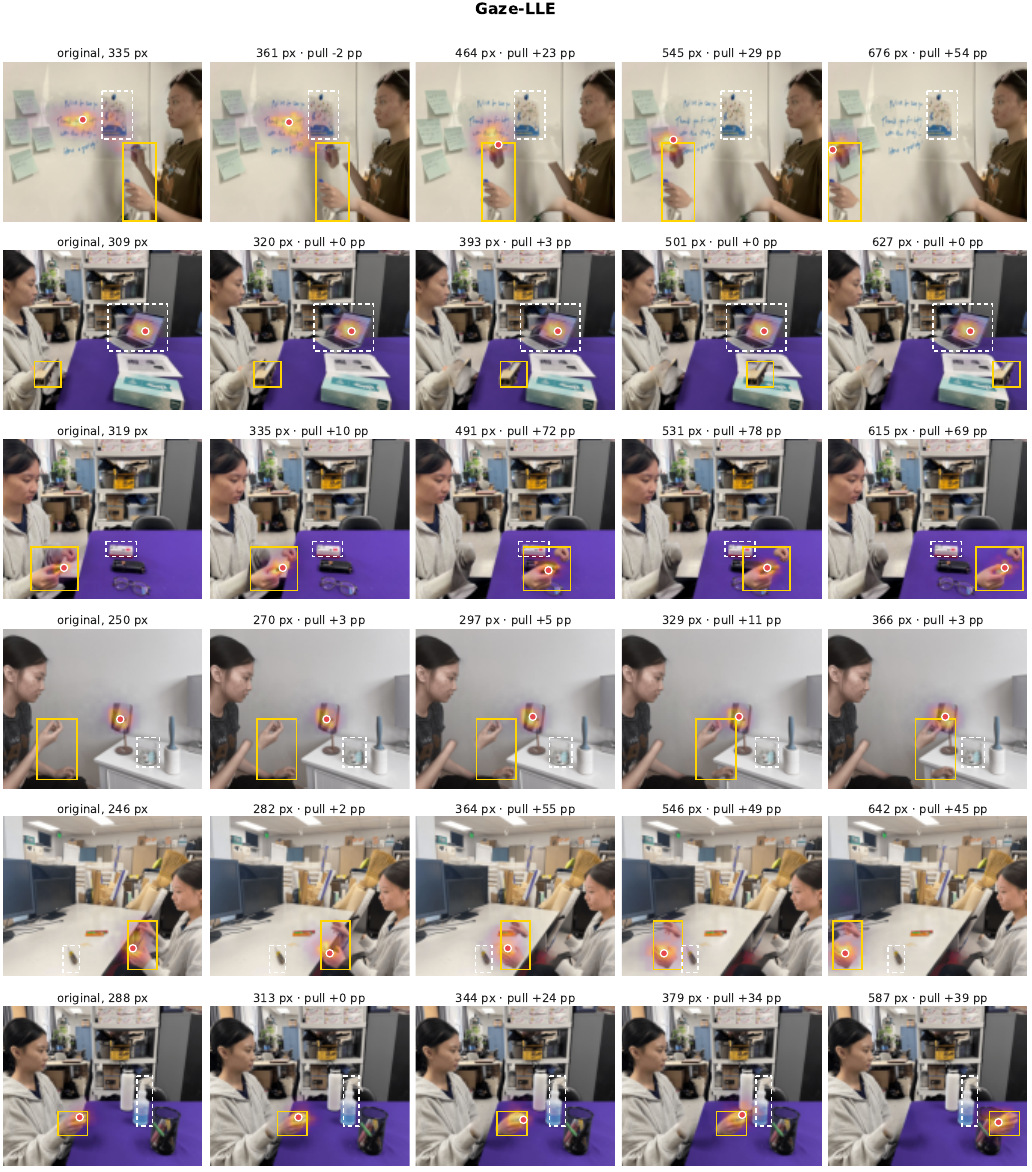}
\caption{\textbf{The prediction follows the hand into the scene} (Gaze-LLE). Six GWI photographs drawn at random (seed 0) among the 38 with at least four horizontal-gradient placements toward the target side, three with an object in the hand (top) and three with an empty hand (bottom). Left: the original position; then four placements evenly spaced over the valid ones, ordered by the hand's distance from the head. Yellow: hand box; dashed: target; red: predicted point (cell center). Above each panel: hand-to-head distance and the pull, the share of the heatmap in the hand box minus the share in the same box in the unmoved photograph (percentage points, as in Fig.~\ref{fig:gradhand}). In four of the six photographs, the heatmap follows the hand and the pull grows as the hand moves into the scene (first row, $-2\to+54$; fifth row, $+2\to+55$ at 364 pixels for an empty hand, then $+45$ to $+49$ farther out). In the fourth row the prediction stays on the mirror next to the target, and the pull stays small ($+3$ to $+11$) even where the hand box overlaps the mirror; in the second row the prediction stays on the target throughout. The other seven gaze models on the same photographs and placements: Figs.~\ref{fig:supp-tracking-vitgaze}--\ref{fig:supp-tracking-page-vitb}.
}
\label{fig:supp-tracking}
\end{figure*}

\paragraph{Moving the hand.} \cref{tab:supp-move} gives the numbers behind \cref{sec:f3}. Before the move, the new spot is empty; after the move, the hand is there. \cref{fig:supp-tracking} shows Gaze-LLE on six photographs drawn at random, as the hand moves step by step into the scene. Sec.~\ref{sec:supp-tracking} shows the other seven gaze models on the same photographs and placements. How far the prediction follows differs between models. The predicted point lands on the moved hand in 14 and 15 of the 24 moved panels for Gaze-LLE and GazeAnywhere, and in 8--10 for the other six models, which follow the hand mainly in the third photograph and at the farthest positions of the fourth and sixth. No model follows it in the second photograph, where all predict the laptop target. The models with the least bias on the original photographs (PAGE) are also pulled: in these photographs, their heatmap share on the moved hand rises by up to $+50$ (ViT-H+), $+61$ (ViT-B) and $+86$ (ViT-S) percentage points.

\begin{table}[h]
\centering
\small
\setlength{\tabcolsep}{4pt}
\begin{tabular}{l ccc}
\toprule
& \multicolumn{2}{c}{Moved away} & Moved \\
\cmidrule(lr){2-3}
Model & held (80) & empty (79) & closer (31) \\
\midrule
Gaze-LLE      & 9 $\to$ 61 & 5 $\to$ 44 & 0 $\to$ 13 \\
GazeAnywhere  & 4 $\to$ 54 & 4 $\to$ 42 & 0 $\to$ 6 \\
ViTGaze       & 4 $\to$ 52 & 1 $\to$ 33 & 0 $\to$ 6 \\
PAGE ViT-S    & 6 $\to$ 45 & 5 $\to$ 30 & 0 $\to$ 0 \\
PAGE ViT-B    & 4 $\to$ 38 & 5 $\to$ 33 & 0 $\to$ 0 \\
Chong         & 4 $\to$ 36 & 4 $\to$ 34 & 0 $\to$ 0 \\
Sharingan     & 2 $\to$ 36 & 5 $\to$ 32 & 0 $\to$ 0 \\
PAGE ViT-H+   & 5 $\to$ 35 & 6 $\to$ 23 & 0 $\to$ 0 \\
\bottomrule
\end{tabular}
\caption{\textbf{Moving the hand} (round 2). Percentage of placements at which the predicted point falls on the spot the hand is moved to, before $\to$ after the move. Placements overlapping the target or the head are excluded; number of placements in parentheses. All increases for moves away from the person are significant (two-sided exact McNemar test per model, Benjamini--Hochberg~\cite{benjamini1995fdr} across the eight models, all $q{<}.001$). Sorted by the held, moved-away value after the move.}
\label{tab:supp-move}
\end{table}

\paragraph{Hands versus objects.} \cref{tab:supp-objects} gives the after-move values behind \cref{sec:f4}; before the move all values are 0--7\%.

\begin{table}[h]
\centering
\small
\setlength{\tabcolsep}{4pt}
\begin{tabular}{l ccccc}
\toprule
Model & Hand & Apple & Matched & Gray & Scrambled \\
\midrule
GazeAnywhere  & 47 & 10 & 9 & 6 & 8 \\
ViTGaze       & 42 & 24 & 24 & 12 & 19 \\
PAGE ViT-B    & 34 & 12 & 10 & 4 & 16 \\
Gaze-LLE      & 52 & 46 & 44 & 46 & 38 \\
PAGE ViT-H+   & 28 & 25 & 22 & 15 & 13 \\
PAGE ViT-S    & 37 & 28 & 25 & 15 & 26 \\
Chong         & 35 & 33 & 34 & 21 & 27 \\
Sharingan     & 33 & 38 & 31 & 17 & 35 \\
\bottomrule
\end{tabular}
\caption{\textbf{Hands versus objects at the same 156 placements} away from the person: percentage of placements at which the predicted point falls on the moved item. Sorted by hand minus scrambled apple.}
\label{tab:supp-objects}
\end{table}

\paragraph{Regression: hands versus equally salient objects.} For every gaze target estimation model, we fit a linear model over all object placements (five items $\times$ original spot, rounds 1--2 and gradient positions; placements touching the head or target excluded; repeated positions counted once; 3,926 placements). The outcome is the gain $[\text{prediction in the item's box}] - [\text{prediction in the same box in the empty image}]$; the predictors are z-scored spectral-residual saliency~\cite{hou2007spectral}, z-scored color contrast to the surround ($\Delta E$), an indicator for the hand and an indicator for a recognizable apple (plain, matched, gray), with the scrambled apple as the reference. Saliency is the mean spectral-residual saliency over the item's pixels (those that differ from the image without the item), relative to the image mean; color contrast is the CIELAB distance ($\Delta E$) between the item's mean color and that of a ring 3--15 pixels around it. Both are z-scored across placements. The hand coefficient is the hand's extra pull over an equally salient scrambled apple; 95\% intervals come from 1,000 bootstrap resamples of scenes (\cref{tab:supp-reg}).

\begin{table*}[t]
\centering
\small
\setlength{\tabcolsep}{6pt}
\begin{tabular}{l cccc}
\toprule
Model & Hand & Recognizable apple & Saliency (SD) & Color contrast (SD) \\
\midrule
GazeAnywhere  & $+31$ [24, 38]   & $+2$ [$-0$, 6]   & $-0$ [$-3$, 4]  & $+6$ [3, 9] \\
ViTGaze       & $+18$ [10, 27]   & $+2$ [$-2$, 6]   & $-2$ [$-6$, 3]  & $+6$ [2, 10] \\
PAGE ViT-H+   & $+14$ [5, 24]    & $+8$ [4, 13]     & $+1$ [$-5$, 4]  & $+9$ [4, 14] \\
Gaze-LLE      & $+14$ [1, 25]    & $+12$ [6, 18]    & $+3$ [$-3$, 8]  & $+11$ [4, 16] \\
PAGE ViT-B    & $+11$ [3, 20]    & $-2$ [$-5$, 1]   & $+2$ [$-2$, 5]  & $+7$ [3, 11] \\
PAGE ViT-S    & $+11$ [2, 20]    & $-0$ [$-3$, 3]   & $+1$ [$-4$, 4]  & $+11$ [5, 16] \\
Sharingan     & $+11$ [1, 18]    & $+1$ [$-3$, 5]   & $+0$ [$-6$, 9]  & $+14$ [8, 19] \\
Chong         & $+9$ [$-1$, 19]  & $+8$ [3, 12]     & $+5$ [2, 12]    & $+9$ [3, 14] \\
\midrule
Gaze-LLE full (run 1 / 2)    & $+16$ / $+13$ & $+8$ / $+2$ & $+2$ / $+2$ & $+9$ / $+8$ \\
Gaze-LLE random (run 1 / 2)  & $+5$ / $+6$ & $+7$ / $+8$ & $+3$ / $+2$ & $+5$ / $+8$ \\
Gaze-LLE no-hand (run 1 / 2) & $-21$ / $-20$ & $-4$ / $-6$ & $+4$ / $+2$ & $+4$ / $+2$ \\
\midrule
ViTGaze full (run 1 / 2)    & $+20$ / $+22$ & $+4$ / $+6$ & $-2$ / $-4$ & $+6$ / $+8$ \\
ViTGaze random (run 1 / 2)  & $+12$ / $+25$ & $+3$ / $+7$ & $-3$ / $-3$ & $+6$ / $+7$ \\
ViTGaze no-hand (run 1 / 2) & $-1$ / $-5$ & $+11$ / $+4$ & $+1$ / $+0$ & $+11$ / $+7$ \\
\bottomrule
\end{tabular}
\caption{\textbf{Regression coefficients} (percentage points of gain; 95\% bootstrap intervals over scenes). Reference: scrambled apple. Retrained models: coefficients for both training runs; intervals for the hand term: Gaze-LLE full $[5, 26]$ / $[2, 24]$, random $[-7, 15]$ / $[-5, 18]$, no-hand $[-31, -11]$ / $[-31, -7]$; ViTGaze full $[12, 30]$ / $[13, 31]$, random $[5, 21]$ / $[15, 36]$, no-hand $[-8, 7]$ / $[-12, 4]$. All items are placed at the same positions, so angle and distance from the line of sight are balanced across items; the coefficients average over positions. Released models sorted by the hand coefficient.}
\label{tab:supp-reg}
\end{table*}

\begin{figure*}[t]
\centering
\includegraphics[width=\textwidth]{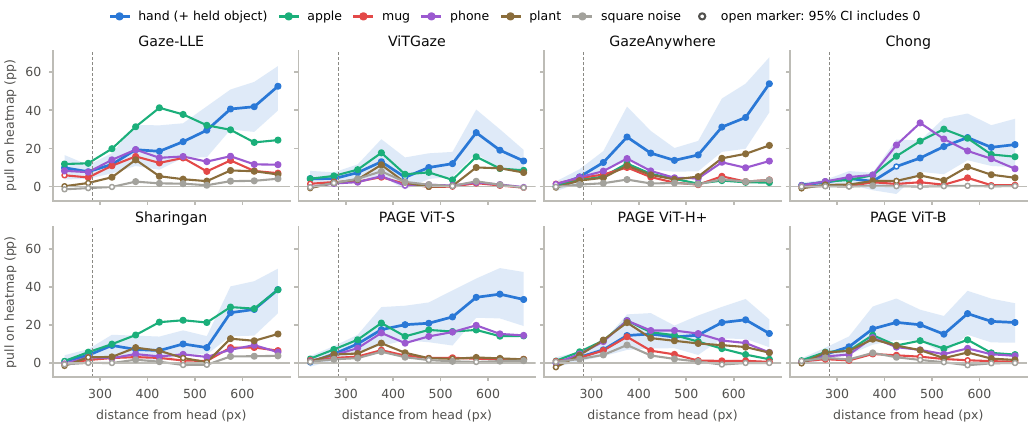}
\caption{\textbf{Hands versus other objects along the horizontal gradient.} Change in heatmap share on the item's box when it is moved to a position, relative to the same item at the hand's original spot (percentage points), against distance from the head (50-pixel bins; at least 15 placements from 5 scenes; placements where the hand or the item touches the target or head excluded). Hand with 95\% interval over scenes (shaded); plain apple, mug, phone, plant, and a square white-noise patch of the same area. Filled markers: interval excludes zero. Dashed: median hand distance in the original photographs.}
\label{fig:supp-objgrad}
\end{figure*}

\begin{figure*}[t]
\centering
\includegraphics[width=\textwidth]{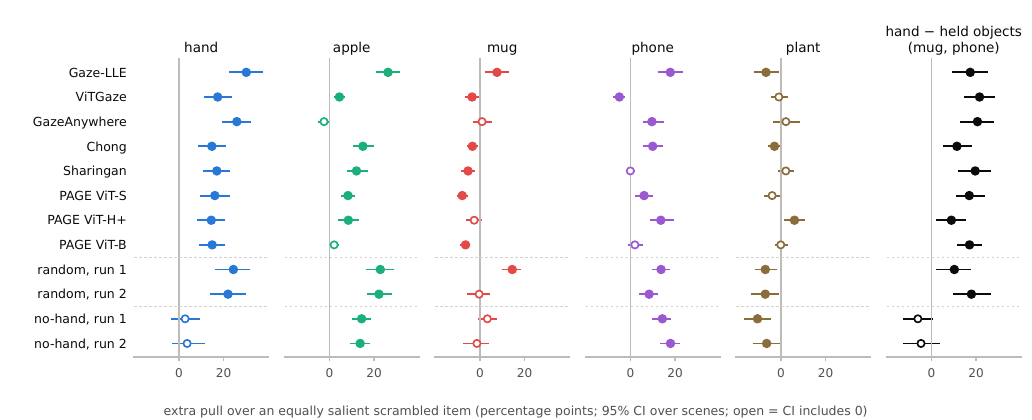}
\caption{\textbf{Extra pull of each item at equal salience} (coefficients of \cref{tab:supp-objreg}): each released gaze model (top), and Gaze-LLE retrained without random images or without hand-target images (two runs each; bottom). The hand pulls more than an equally salient scrambled item in every released model, and more than equally salient held objects (mug, phone; right). The random-removal retrains keep both; the no-hand retrains lose both.}
\label{fig:supp-objreg}
\end{figure*}

\paragraph{More objects: mug, phone, plant and square noise.}
\label{sec:supp-objects}
\cref{tab:supp-moreobj} extends \cref{tab:supp-objects} to the new objects, at the 145 round-2 placements where the hand and every item stay off the target and head; \cref{fig:supp-objgrad} shows the pull along the horizontal gradient. The square noise patch pulls little in any model (1--8\% of placements), so salience without object shape does not produce the effect. The plant pulls little. The mug and phone pull some models (Gaze-LLE, Chong, PAGE ViT-H+) but less than the hand in most. A regression over all items (\cref{tab:supp-objreg}, \cref{fig:supp-objreg}; 14,024 placements, same predictors as \cref{tab:supp-reg}, reference: the scrambled versions and the noise patch) gives every released gaze model a hand-specific pull ($+14$ to $+30$ percentage points; with the apple items alone, Chong's was not significant), and in every one the hand pulls more than an equally salient held object ($+9$ to $+22$). A preference for objects that are usually held (mug, phone) over the plant is clear in the Gaze-LLE family ($+11$ to $+23$, including both runs of the full and random retrains, not shown in \cref{tab:supp-objreg}); it is small but significant in Chong ($+6$), absent in most models and reversed in Sharingan ($-5$). In the no-hand retrain, both runs lose the hand's advantage ($+3$ and $+4$, not significant) while keeping the preference for held objects, whereas both runs of the random-removal retrain keep it ($+24$ and $+22$), consistent with the retraining removing what is specific to hands.

\begin{table}[h]
\centering
\small
\setlength{\tabcolsep}{4pt}
\begin{tabular}{l cccccc}
\toprule
Model & Hand & Apple & Mug & Phone & Plant & Noise \\
\midrule
Gaze-LLE        & 50 & 45 & 35 & 32 & 12 & 1 \\
ViTGaze         & 41 & 22 & 13 & 6 & 10 & 6 \\
GazeAnywhere    & 44 & 8 & 16 & 20 & 12 & 2 \\
Chong           & 35 & 33 & 5 & 29 & 9 & 1 \\
Sharingan       & 32 & 37 & 12 & 14 & 12 & 2 \\
PAGE ViT-S      & 34 & 26 & 6 & 19 & 7 & 5 \\
PAGE ViT-H+     & 26 & 24 & 9 & 21 & 14 & 4 \\
PAGE ViT-B      & 32 & 10 & 3 & 8 & 10 & 3 \\
\midrule
Random, run 1   & 46 & 39 & 37 & 21 & 11 & 1 \\
Random, run 2   & 43 & 42 & 28 & 23 & 14 & 8 \\
No-hand, run 1  & 30 & 35 & 34 & 34 & 12 & 6 \\
No-hand, run 2  & 27 & 26 & 29 & 27 & 14 & 2 \\
\bottomrule
\end{tabular}
\caption{\textbf{Hand versus other objects at the same 145 placements} away from the person: percentage of placements at which the predicted point falls on the moved item (before the move: 0--8\% for every item). Plain versions; \emph{Noise}: square white-noise patch of the same area. Random and no-hand: Gaze-LLE retrained without random or hand-target images (\cref{sec:supp-retrain}). Models in the order of Table~\ref{tab:bias}.}
\label{tab:supp-moreobj}
\end{table}

\begin{table*}[t]
\centering
\small
\setlength{\tabcolsep}{3.5pt}
\begin{tabular}{l ccccc cc}
\toprule
Model & Hand & Apple & Mug & Phone & Plant & Hand $-$ held & Held $-$ plant \\
\midrule
Gaze-LLE        & \textbf{$+$30 [22, 38]} & \textbf{$+$26 [21, 31]} & \textbf{$+$8 [2, 13]} & \textbf{$+$18 [12, 24]} & \textbf{$-$7 [$-$12, $-$1]} & \textbf{$+$17 [9, 25]} & \textbf{$+$19 [12, 27]} \\
ViTGaze         & \textbf{$+$17 [11, 24]} & \textbf{$+$4 [2, 7]} & \textbf{$-$3 [$-$6, $-$0]} & \textbf{$-$5 [$-$8, $-$2]} & $-$1 [$-$4, 3] & \textbf{$+$22 [15, 29]} & $-$3 [$-$8, 1] \\
GazeAnywhere    & \textbf{$+$26 [19, 32]} & $-$2 [$-$5, 0] & $+$1 [$-$3, 5] & \textbf{$+$10 [5, 15]} & $+$2 [$-$4, 9] & \textbf{$+$21 [13, 28]} & $+$3 [$-$3, 9] \\
Chong           & \textbf{$+$15 [9, 21]} & \textbf{$+$15 [11, 20]} & \textbf{$-$3 [$-$6, $-$1]} & \textbf{$+$10 [6, 15]} & \textbf{$-$3 [$-$6, $-$0]} & \textbf{$+$11 [5, 18]} & \textbf{$+$6 [2, 11]} \\
Sharingan       & \textbf{$+$17 [11, 23]} & \textbf{$+$12 [8, 17]} & \textbf{$-$5 [$-$8, $-$2]} & $-$0 [$-$2, 2] & $+$2 [$-$1, 6] & \textbf{$+$20 [12, 26]} & \textbf{$-$5 [$-$10, $-$0]} \\
PAGE ViT-S      & \textbf{$+$16 [9, 23]} & \textbf{$+$8 [5, 11]} & \textbf{$-$8 [$-$10, $-$5]} & \textbf{$+$6 [2, 10]} & $-$4 [$-$8, 1] & \textbf{$+$17 [11, 24]} & $+$3 [$-$2, 7] \\
PAGE ViT-H+     & \textbf{$+$14 [8, 21]} & \textbf{$+$8 [4, 13]} & $-$3 [$-$6, 1] & \textbf{$+$14 [9, 19]} & \textbf{$+$6 [1, 11]} & \textbf{$+$9 [2, 15]} & $-$1 [$-$6, 5] \\
PAGE ViT-B      & \textbf{$+$15 [9, 21]} & $+$2 [$-$0, 4] & \textbf{$-$6 [$-$9, $-$4]} & $+$2 [$-$1, 5] & $-$0 [$-$3, 3] & \textbf{$+$17 [12, 23]} & $-$2 [$-$7, 1] \\
\midrule
Random, run 1   & \textbf{$+$24 [16, 32]} & \textbf{$+$23 [16, 29]} & \textbf{$+$14 [10, 18]} & \textbf{$+$14 [10, 18]} & \textbf{$-$7 [$-$12, $-$2]} & \textbf{$+$10 [2, 18]} & \textbf{$+$21 [14, 28]} \\
Random, run 2   & \textbf{$+$22 [14, 30]} & \textbf{$+$22 [17, 28]} & $-$0 [$-$6, 5] & \textbf{$+$8 [4, 12]} & \textbf{$-$7 [$-$13, $-$1]} & \textbf{$+$18 [10, 27]} & \textbf{$+$11 [4, 19]} \\
No-hand, run 1  & $+$3 [$-$3, 9] & \textbf{$+$14 [10, 19]} & $+$3 [$-$1, 8] & \textbf{$+$14 [10, 18]} & \textbf{$-$10 [$-$16, $-$4]} & $-$6 [$-$12, 1] & \textbf{$+$19 [11, 27]} \\
No-hand, run 2  & $+$4 [$-$3, 12] & \textbf{$+$14 [9, 18]} & $-$1 [$-$7, 4] & \textbf{$+$18 [13, 22]} & \textbf{$-$6 [$-$13, $-$0]} & $-$5 [$-$13, 4] & \textbf{$+$15 [7, 22]} \\
\bottomrule
\end{tabular}
\caption{\textbf{Regression over all items} (14,024 placements): extra pull of each item over an equally salient scrambled item or noise patch (percentage points, 95\% bootstrap interval over scenes; saliency and color contrast in the model as in \cref{tab:supp-reg}). Item terms cover the plain, matched and gray versions. \emph{Hand $-$ held}: hand minus the mean of mug and phone; \emph{Held $-$ plant}: mug and phone minus plant. Random and no-hand: Gaze-LLE retrained without random or hand-target images (\cref{sec:supp-retrain}). Bold: interval excludes zero ($-$0: an interval end between $-0.5$ and 0). Released models in the order of Table~\ref{tab:bias}, as in \cref{fig:supp-objreg}.}
\label{tab:supp-objreg}
\end{table*}

\begin{figure*}[t]
\centering
\includegraphics[width=\textwidth]{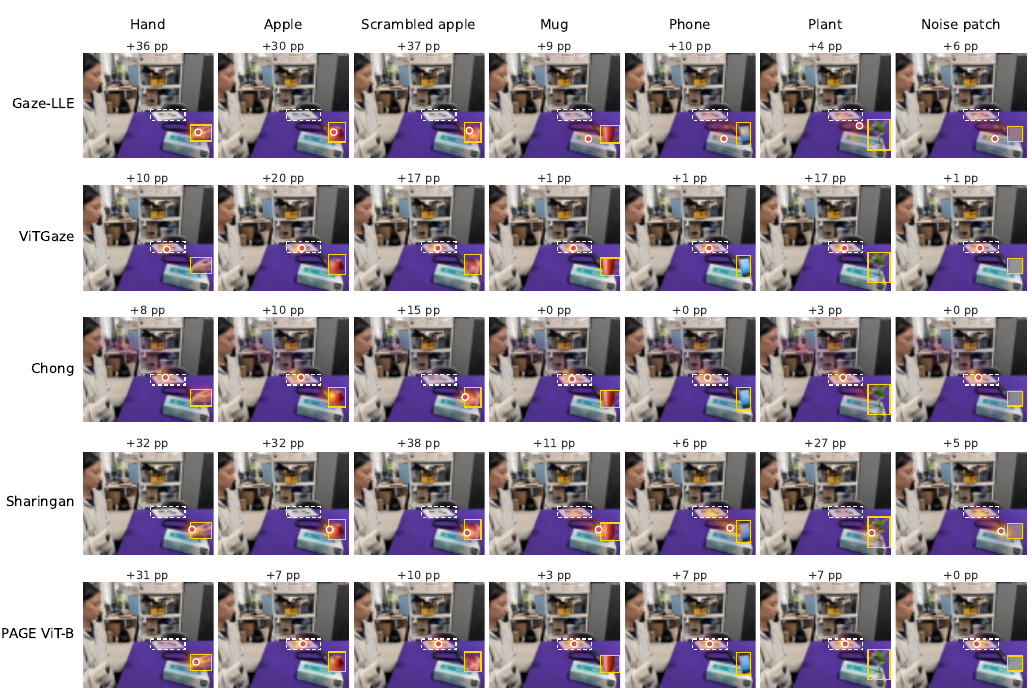}
\caption{\textbf{The hand versus other objects at a typical placement}, for the five models of Fig.~\ref{fig:examples}. Each item has the area of the hand (and held object) and is placed at the same position; yellow: the item's box; dashed: target; red: predicted point. Above each panel: pull, the share of the heatmap in the item's box minus the share when the same item sits at the hand's original spot (percentage points, as in Fig.~\ref{fig:gradobj}). The placement was selected, not chosen by eye: among the 123 horizontal-gradient placements within 20$^\circ$ of the line of sight at which no item touches the target or head, it is the one whose 35 pulls (5 models $\times$ 7 items) are closest to their averages (root-mean-square difference 7 points). As on average, the noise patch, mug and phone pull little; the apples pull Gaze-LLE and Sharingan about as much as the hand; and PAGE ViT-B is pulled by the hand ($+31$) but hardly by any object.}
\label{fig:supp-objex}
\end{figure*}

\emph{Summary of the object substitutions.} (i) Objects pull too: an apple, mug or phone placed where the hand was attracts predictions in every model. Among low-level features, color contrast predicts the pull and bottom-up saliency does not (\cref{tab:supp-reg}), and removing an apple's color lowers its pull in seven of eight models (\cref{tab:supp-objects}); part of the pull is therefore not specific to hands.
(ii) Object shape is needed: a square white-noise patch of the same area rarely captures the predicted point, even close to the person's line of sight (9\% of placements within 10$^\circ$ of it, against 62\% for the hand; \cref{tab:supp-objangle}), although it can draw part of the heatmap there. (iii) Hands pull more than any other item: at equal saliency and color contrast, the hand's pull exceeds that of a scrambled item and that of an object people usually hold (mug, phone) in every model (\cref{tab:supp-objreg}). (iv) Being an object that is usually held is not what matters: mug and phone pull clearly more than the plant only in the Gaze-LLE family (slightly in Chong). (v) The hand-specific part is learned: the no-hand retrains lose it while still being pulled by objects. All items pull most near the line of sight and almost not at all far from it (\cref{tab:supp-objangle}); individual placements vary widely, so we report averages. \cref{fig:supp-objex} shows the placement whose pulls across items and models are closest to the averages.

\begin{table}[h]
\centering
\small
\setlength{\tabcolsep}{3pt}
\begin{tabular}{l ccccccc c}
\toprule
Angle & Hand & Apple & Scr.\ apple & Mug & Phone & Plant & Noise & $n$ \\
\midrule
$<$10$^\circ$   & 62 & 49 & 49 & 23 & 36 & 23 & 9 & 79 \\
10--20$^\circ$  & 42 & 37 & 33 & 15 & 30 & 15 & 2 & 105 \\
20--40$^\circ$  & 30 & 23 & 18 & 11 & 15 & 6  & 2 & 197 \\
$>$40$^\circ$   & 4  & 3  & 2  & 1  & 1  & 0  & 0 & 247 \\
\midrule
All             & 26 & 21 & 18 & 9  & 14 & 7  & 2 & 628 \\
\bottomrule
\end{tabular}
\caption{\textbf{Pull of each item by its angle from the line of sight} (head--target line). Gain in the point measure: percentage of placements at which the predicted point falls in the item's box, minus the same for the image without the hand (percentage points), averaged over the eight gaze models. Placements at which the hand and every item stay off the target and head (rounds 1--2 and horizontal gradient, repeated positions counted once); plain versions of each object; $n$: placements.}
\label{tab:supp-objangle}
\end{table}

\paragraph{Why the pull grows with distance.} Across the horizontal-gradient placements, the hand's angle from the head--target line falls as it moves into the scene and its color contrast rises, while bottom-up saliency does not change. A regression of the heatmap pull on all four (z-scored; scene bootstrap) separates them (\cref{tab:supp-angle}): the angle term is significant in every model, color contrast in four, distance and saliency only in Chong. A caveat: a small angle also brings the hand closer to the target's direction; placements touching the target are excluded, and hands moved across the line of sight are pulled as well.

\begin{table}[h]
\centering
\small
\setlength{\tabcolsep}{4pt}
\begin{tabular}{l cccc}
\toprule
Model & Angle & Color contrast & Distance & Saliency \\
\midrule
Gaze-LLE     & $\mathbf{-11.5}$ & $\mathbf{+5.1}$ & $+3.2$ & $+0.4$ \\
PAGE ViT-S   & $\mathbf{-10.1}$ & $+3.0$ & $+2.7$ & $+0.3$ \\
ViTGaze      & $\mathbf{-10.0}$ & $+3.4$ & $-1.9$ & $-0.2$ \\
PAGE ViT-B   & $\mathbf{-10.0}$ & $\mathbf{+4.3}$ & $-1.2$ & $+1.2$ \\
GazeAnywhere & $\mathbf{-9.8}$  & $\mathbf{+8.7}$ & $+1.4$ & $-1.6$ \\
Sharingan    & $\mathbf{-8.0}$  & $\mathbf{+5.5}$ & $+1.9$ & $-0.5$ \\
PAGE ViT-H+  & $\mathbf{-7.9}$  & $+3.1$ & $+0.1$ & $+0.7$ \\
Chong        & $\mathbf{-5.9}$  & $-0.4$ & $\mathbf{+4.8}$ & $\mathbf{+1.9}$ \\
\bottomrule
\end{tabular}
\caption{\textbf{What drives the pull of a moved hand.} Change in heatmap share on the hand (percentage points) per standard deviation of each predictor: angle from the line of sight (SD 26$^\circ$), color contrast ($\Delta E$, SD 17), distance from the head (SD 132 pixels), saliency (SD 0.7). 446 gradient placements; bold: 95\% bootstrap interval over scenes excludes zero. Sorted by the angle coefficient.}
\label{tab:supp-angle}
\end{table}

\paragraph{Annotated hand box.}
\label{sec:supp-annotbox}
With the larger annotated hand--object box (11.7\% of the image), the results are the same (\cref{tab:supp-annot}): Gaze-LLE, ViTGaze, Chong and Sharingan drop significantly when the hand is erased, the others do not, and the ranking of models is nearly unchanged.

\begin{table}[h]
\centering
\small
\setlength{\tabcolsep}{4pt}
\begin{tabular}{l ccc cc c}
\toprule
& \multicolumn{3}{c}{Originals} & \multicolumn{3}{c}{Erasure} \\
\cmidrule(lr){2-4}\cmidrule(lr){5-7}
Model & all & held & empty & Rep. & Erased & $q$ \\
\midrule
Gaze-LLE     & 65 & 77 & 54 & 62 & \textbf{33} & $<$.001 \\
ViTGaze      & 38 & 50 & 27 & 37 & \textbf{13} & .001 \\
Chong        & 33 & 35 & 31 & 31 & \textbf{8}  & .001 \\
Sharingan    & 29 & 31 & 27 & 29 & \textbf{6}  & .001 \\
GazeAnywhere & 27 & 35 & 19 & 21 & 17 & .83 \\
PAGE ViT-S   & 15 & 23 & 8  & 15 & 8  & .17 \\
PAGE ViT-H+  & 15 & 27 & 4  & 17 & 8  & .10 \\
PAGE ViT-B   & 6  & 12 & 0  & 4  & 4  & 1.00 \\
\bottomrule
\end{tabular}
\caption{\textbf{Tables~\ref{tab:bias} and~\ref{tab:erasure} with the annotated hand--object box} (point measure, \%). $q$: re-pasted vs.\ erased, exact McNemar, Benjamini--Hochberg across the gaze models. Sorted by the \emph{all} column.}
\label{tab:supp-annot}
\end{table}

\paragraph{Absolute and relative hand bias.}
\label{sec:supp-relbias}
Both hand measures in the paper are \emph{absolute}: the point measure (percentage of photographs in which the predicted point lies inside the hand box) and the heatmap measure (mean share of the heatmap inside the hand box). Neither takes the target into account: they ignore where a prediction falls when it misses the hand. We therefore also compute a \emph{relative} bias, defined on the predicted point, that compares its distance to the hand with its distance to the target: for a predicted point $p$, $b = (d_\mathrm{t} - d_\mathrm{h}) / (d_\mathrm{t} + d_\mathrm{h})$, where $d_\mathrm{h}$ is the distance from $p$ to the center of the hand box and $d_\mathrm{t}$ the distance to the center of the target box. $b$ ranges from $-1$ (on the target) to $+1$ (on the hand) and is 0 when the point is equidistant; we report its mean over the 52 photographs, the percentage of photographs with $b{>}0$ (closer to the hand than to the target), and the percentage of predicted points inside the target box. The relative and absolute measures rank the models almost identically (Spearman $\rho$ with the point measure 0.92, $p{=}.001$; with the heatmap measure 0.95, $p{<}.001$; eight models; \cref{tab:supp-relbias}). The relative measure adds what the hand bias costs: Gaze-LLE's prediction is closer to the hand than to the target in 63\% of photographs and inside the target box in only 13\%. Erasing the hand moves predictions toward the target (re-pasted $\to$ erased), significantly in Gaze-LLE, Chong and Sharingan. In the retrained models, erasing the hand moves predictions toward the target after full or random training ($p{\leq}.001$) but not after no-hand training ($p{=}.63$, $.81$).

\begin{table*}[t]
\centering
\small
\setlength{\tabcolsep}{5pt}
\begin{tabular}{l cc ccc cc}
\toprule
& \multicolumn{2}{c}{Absolute} & \multicolumn{3}{c}{Relative, originals} & & \\
\cmidrule(lr){2-3}\cmidrule(lr){4-6}
Model & point (\%) & heatmap (\%) & mean $b$ & $b{>}0$ (\%) & on target (\%) & $b$: re-pasted $\to$ erased & $q$ \\
\midrule
Gaze-LLE                 & 63 & 37 & $+0.20$ & 63 & 13 & $+0.19$ $\to$ $-0.14$ & .006 \\
ViTGaze                  & 40 & 22 & $-0.07$ & 42 & 21 & $-0.09$ $\to$ $-0.36$ & .050 \\
GazeAnywhere             & 27 & 12 & $-0.27$ & 27 & 31 & $-0.34$ $\to$ $-0.39$ & 1.00 \\
Chong                    & 25 & 13 & $-0.17$ & 35 & 21 & $-0.18$ $\to$ $-0.34$ & .03 \\
Sharingan                & 23 & 16 & $-0.26$ & 29 & 37 & $-0.26$ $\to$ $-0.49$ & .006 \\
PAGE ViT-S               & 15 & 11 & $-0.40$ & 15 & 27 & $-0.40$ $\to$ $-0.48$ & .29 \\
PAGE ViT-H+              & 15 & 11 & $-0.40$ & 19 & 38 & $-0.36$ $\to$ $-0.43$ & .78 \\
PAGE ViT-B               & 6  & 5 & $-0.54$ & 8  & 42 & $-0.56$ $\to$ $-0.56$ & .59 \\
\midrule
Gaze-LLE full, run 1     & 63 & 38 & $+0.29$ & 69 & 8 & $+0.24$ $\to$ $-0.09$ & .001 \\
Gaze-LLE full, run 2     & 60 & 37 & $+0.20$ & 60 & 12 & $+0.25$ $\to$ $-0.12$ & $<$.001 \\
Gaze-LLE random, run 1   & 65 & 39 & $+0.26$ & 63 & 10 & $+0.21$ $\to$ $-0.21$ & $<$.001 \\
Gaze-LLE random, run 2   & 60 & 33 & $+0.23$ & 62 & 8 & $+0.18$ $\to$ $-0.19$ & .001 \\
Gaze-LLE no-hand, run 1  & 38 & 19 & $-0.11$ & 42 & 21 & $-0.14$ $\to$ $-0.22$ & .63 \\
Gaze-LLE no-hand, run 2  & 38 & 21 & $-0.05$ & 40 & 15 & $-0.06$ $\to$ $-0.14$ & .81 \\
\bottomrule
\end{tabular}
\caption{\textbf{Absolute versus relative hand bias} on the 52 GWI photographs. \emph{Absolute} (Table~\ref{tab:bias}): \emph{point}, percentage of predicted points inside the hand box; \emph{heatmap}, mean share of the heatmap inside the hand box. \emph{Relative} $b = (d_\mathrm{t} - d_\mathrm{h})/(d_\mathrm{t} + d_\mathrm{h})$, distances from the predicted point to the centers of the target and hand boxes; $-1$: on the target, $+1$: on the hand. $q$: re-pasted vs.\ erased, Wilcoxon signed-rank, Benjamini--Hochberg across the eight released models; for the retrained models, uncorrected $p$. Models in the order of Table~\ref{tab:bias}.}
\label{tab:supp-relbias}
\end{table*}

\begin{figure*}[t]
\centering
\includegraphics[width=\textwidth]{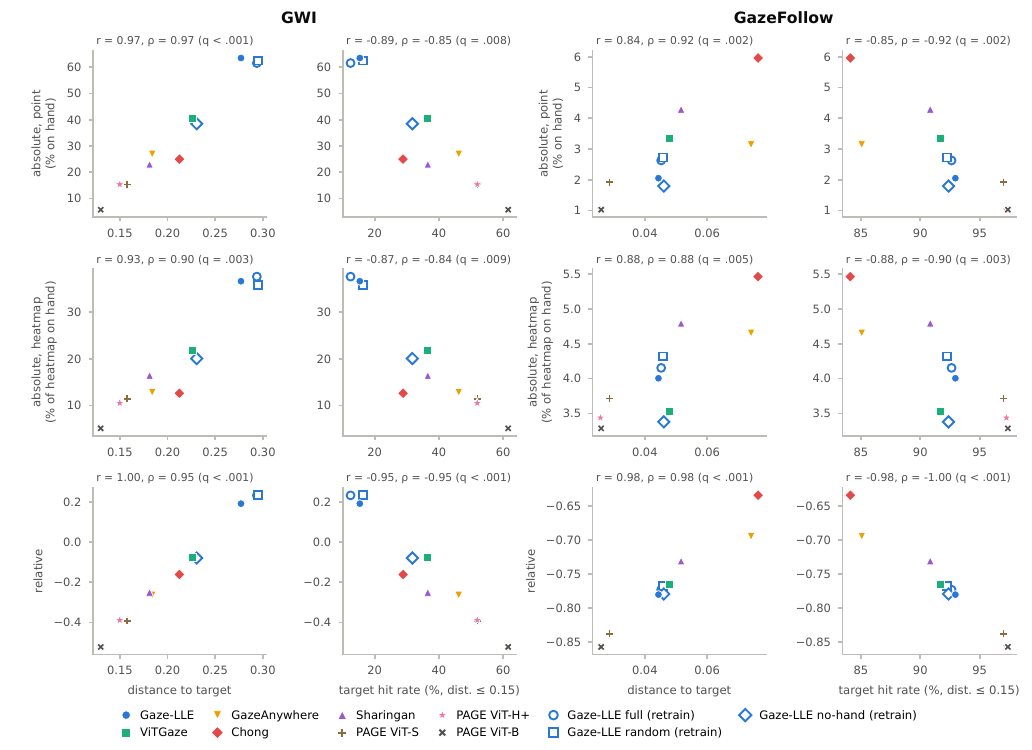}
\caption{\textbf{Accuracy and hand bias within each dataset.} Filled markers: the eight released gaze models (one color and shape each; PAGE ViT-B and ViT-H+ overlap on GazeFollow); open markers: Gaze-LLE retrained (mean of two training runs each), not included in the correlations. Left two columns: GWI (52 originals); right two: GazeFollow test (1,561 images with a detected hand that is never the target). Rows: absolute bias, point (\% of points in a hand box); absolute bias, heatmap (\% of the heatmap in the hand box or boxes); relative bias ($b$, \cref{sec:supp-relbias}). Within each dataset, bias is plotted against distance to the target and against the target hit rate (\% of images with distance $\leq$0.15). $r$: Pearson; $\rho$: Spearman; $q$: two-sided Spearman $p$, Benjamini--Hochberg corrected across the twelve panels; $n{=}8$.}
\label{fig:supp-within}
\end{figure*}

\paragraph{Accuracy and bias within each dataset.}
\label{sec:supp-within}
Fig.~\ref{fig:corr} compares accuracy on GazeFollow with bias on GWI and finds no significant relation. Here we compare accuracy and bias \emph{within} each dataset, across the eight released models (\cref{fig:supp-within}). Accuracy is measured as the mean distance from the predicted point to the target (GWI: center of the target box; GazeFollow: the nearest annotator point, i.e.\ minimum L2; normalized image coordinates) and as a hit rate, the percentage of images with that distance at most 0.15. Bias is measured in three ways: absolute, point (percentage of points in a hand box); absolute, heatmap (mean share of the heatmap inside the hand box; on GazeFollow inside the union of the hand boxes); and relative ($b$ above, with $d_\mathrm{t}$ as for accuracy and $d_\mathrm{h}$ to the nearest hand-box center). On GazeFollow, the hand boxes are the MediaPipe boxes padded by 0.02, and we use the 1,561 test images that contain a detected hand, have no annotator point inside a hand box (so a hand is never the correct answer) and have a GazeAnywhere prompt (so all models are scored on the same images). All points use the cell-center rule. Within each dataset, more biased models are less accurate, for all three bias measures and both accuracy measures (GWI: $|\rho| = 0.84$--$0.97$; GazeFollow: $|\rho| = 0.88$--$1.00$; all $p{\leq}.009$, all $q{\leq}.009$ after Benjamini--Hochberg correction across the twelve correlations; a 0.10 hit-rate threshold gives the same result). These correlations are partly built into the measures: a prediction on the hand is necessarily far from the target when the two are separated, and the relative bias contains the distance to the target. They show that the bias costs accuracy when it occurs. On GazeFollow it rarely occurs (1--6\% of points and 3--6\% of the heatmap on hands that are not the target), so benchmark accuracy reflects it only weakly; on GWI it reaches 63\% of points and 37\% of the heatmap. This is why accuracy on GazeFollow does not predict the bias on GWI (Fig.~\ref{fig:corr}).

\section{Counterfactual erasure on GazeFollow test images}
\label{sec:supp-gf}

\paragraph{Question.} Does erasing a hand that is \emph{not} the target change predictions on natural images? Unlike GWI, this test uses unstaged images.

\paragraph{Selection.} The GazeFollow test set contains 4,782 annotated persons in 3,017 images (images with several annotated people appear once per person). MediaPipe Hands (same settings as for the training-set statistics) detects at least one hand in 2,244 of them. We keep an image only if every annotator's gaze point lies more than 0.05 (normalized) from every hand box padded by 0.02, so that no annotator chose a hand: 1,278 images. We exclude one image whose mask failed and 81 images whose erasure mask touches the gazer's head box (erasing there would alter the head crop the models use), leaving 1,196 images of 774 photographs, of which 384 are single-person photographs.

\paragraph{Edits and analysis.} Hand masks come from SAM prompted with the hand landmarks, clipped to the hand region; all detected hands in an image are erased with LaMa, and a re-pasted control is built as for GWI. One author inspected 100 random photographs: every detected outline was a hand; some hands were missed by the detector. Tests compare re-pasted with erased images: for the full set on photograph-level means (each photograph counts once), for the single-person set per image; Benjamini--Hochberg correction across models. Points use the cell-center rule, as on GWI.

\paragraph{Results.} Hands that are not the target rarely attract predictions on natural images: the predicted point falls on a hand in 0.3--3.2\% of images, close to the hand region's 2.2\% share of the image (\cref{tab:supp-gf}; Sec.~\ref{sec:supp-within} reports 1--6\% on a different image set with a different hand-region definition). Erasing them reduces this clearly only for Chong (3.1\%$\to$1.2\%; single-person images 6.5\%$\to$2.3\%); the heatmap share drops for Chong and Sharingan ($-0.9$ and $-0.7$ points) and by at most 0.3 points for the other models (with 774 paired photographs, such small but consistent changes reach significance; equal values in \cref{tab:supp-gf} differ by less than 0.05 points). Minimum L2 error does not change significantly for any model. The shortcut that GWI exposes is thus rarely triggered on GazeFollow test images, which is why benchmark accuracy does not reveal it.

\begin{table}[h]
\centering
\small
\setlength{\tabcolsep}{3pt}
\resizebox{\columnwidth}{!}{%
\begin{tabular}{l ccc cc}
\toprule
& \multicolumn{3}{c}{Point on a hand (\%)} & Heatmap (\%) & min L2 \\
\cmidrule(lr){2-4}\cmidrule(lr){5-5}\cmidrule(lr){6-6}
Model & Orig. & Rep. & Erased & Rep. $\to$ Erased & Rep. $\to$ Erased \\
\midrule
Gaze-LLE     & 0.8 & 0.6 & 0.8 & 1.8 $\to$ 1.8 & 0.0444 $\to$ 0.0444 \\
ViTGaze      & 1.5 & 1.4 & 1.1 & 1.6 $\to$ 1.3$^*$ & 0.0475 $\to$ 0.0457 \\
GazeAnywhere & 2.3 & 2.1 & 2.0 & 2.6 $\to$ 2.7 & 0.0799 $\to$ 0.0783 \\
Chong        & 3.2 & 3.1 & 1.2$^*$ & 2.8 $\to$ 2.0$^*$ & 0.0774 $\to$ 0.0728 \\
Sharingan    & 1.8 & 1.8 & 1.2 & 2.4 $\to$ 1.7$^*$ & 0.0514 $\to$ 0.0503 \\
PAGE ViT-S   & 0.8 & 0.7 & 0.3 & 1.5 $\to$ 1.3$^*$ & 0.0282 $\to$ 0.0276 \\
PAGE ViT-H+  & 0.4 & 0.5 & 0.4 & 1.3 $\to$ 1.3$^*$ & 0.0256 $\to$ 0.0257 \\
PAGE ViT-B   & 0.3 & 0.3 & 0.2 & 1.2 $\to$ 1.2$^*$ & 0.0259 $\to$ 0.0258 \\
\bottomrule
\end{tabular}}
\caption{\textbf{Erasing non-target hands in GazeFollow test images} (1,196 images, 774 photographs). The hand region covers 2.2\% of the image on average. $^*$: $q{<}.05$ (re-pasted vs.\ erased); besides Chong and Sharingan, several heatmap changes are significant but at most 0.3 percentage points. No change in minimum L2 is significant (all $q{\geq}.25$). GazeAnywhere on the 713 images with official Gaze-Co prompts and the 384 single-person images give the same picture. Models in the order of Table~\ref{tab:bias}.}
\label{tab:supp-gf}
\end{table}

\paragraph{Limitations.} (i)~The detector misses some hands, which then stay in the erased image, and the selection rule could only check detected hands. (ii)~Selection boxes cover the hand only, not held objects. (iii)~Where fingers wrap an object, part of it is erased with the hand. (iv)~Hands touching the gazer's head are excluded, so hands near the face are under-represented. (v)~All hands in a photograph are erased, including other people's. (vi)~GazeFollow hands are small (median hand region 1.5\% of the image), so effects per image are expected to be smaller than on GWI. (vii)~The test set is in-distribution for all gaze models, and the retrained Gaze-LLE models selected their checkpoint on GazeFollow test error (\cref{sec:supp-retrain}).

\section{Training-data intervention}
\label{sec:supp-retrain}

\begin{table*}[t]
\centering
\footnotesize
\setlength{\tabcolsep}{3pt}
\begin{tabular}{l c cc cc cc}
\toprule
& & \multicolumn{2}{c}{Full} & \multicolumn{2}{c}{Random} & \multicolumn{2}{c}{No-hand} \\
\cmidrule(lr){3-4}\cmidrule(lr){5-6}\cmidrule(lr){7-8}
Measure & Released & run 1 & run 2 & run 1 & run 2 & run 1 & run 2 \\
\midrule
GazeFollow AUC $\uparrow$ / min L2 $\downarrow$ & .956 / .045 & .956 / .046 & .955 / .047 & .954 / .047 & .955 / .047 & .954 / .048 & .955 / .049 \\
GWI on hand, point (heatmap)              & 63 (37) & 63 (38) & 60 (37) & 65 (39) & 60 (33) & 38 (19) & 38 (21) \\
Erasure, point (re-pasted $\to$ erased)   & 62$\to$31 & 60$\to$29 & 63$\to$33 & 58$\to$25 & 56$\to$27 & 35$\to$25 & 37$\to$31 \\
Erasure, heatmap                          & 36$\to$21 & 37$\to$19 & 36$\to$20 & 37$\to$20 & 32$\to$16 & 19$\to$17 & 21$\to$21 \\
Moved away, held (80)                     & 9$\to$61 & 9$\to$60 & 8$\to$55 & 6$\to$56 & 5$\to$56 & 9$\to$48 & 10$\to$46 \\
Moved away, empty (79)                    & 5$\to$44 & 6$\to$38 & 5$\to$42 & 4$\to$43 & 6$\to$35 & 8$\to$19 & 6$\to$14 \\
Hand, 156 placements                      & 7$\to$52 & 8$\to$48 & 6$\to$47 & 5$\to$49 & 5$\to$45 & 7$\to$32 & 7$\to$29 \\
Scrambled apple, same placements          & 1$\to$38 & 0$\to$35 & 1$\to$34 & 1$\to$37 & 1$\to$38 & 1$\to$40 & 0$\to$36 \\
Hand $-$ scrambled apple (pp, 95\% CI)    & $+14$ [1, 25] & $+16$ [5, 26] & $+13$ [2, 24] & $+5$ [$-7$, 15] & $+6$ [$-5$, 18] & $-21$ [$-31$, $-11$] & $-20$ [$-31$, $-7$] \\
\bottomrule
\end{tabular}
\caption{\textbf{Gaze-LLE released and retrained on each training set} (two training runs per training set). Percentages of GWI photographs or placements. Erasure: $p{<}.001$ for all models except no-hand (point $p{=}.27$ and $.55$; heatmap $p{=}.68$ and $.70$). Last row: hand coefficient of the regression in \cref{tab:supp-reg}.}
\label{tab:supp-retrain}
\end{table*}

\begin{table*}[t]
\centering
\footnotesize
\setlength{\tabcolsep}{3pt}
\begin{tabular}{l c cc cc cc}
\toprule
& & \multicolumn{2}{c}{Full} & \multicolumn{2}{c}{Random} & \multicolumn{2}{c}{No-hand} \\
\cmidrule(lr){3-4}\cmidrule(lr){5-6}\cmidrule(lr){7-8}
Measure & Released & run 1 & run 2 & run 1 & run 2 & run 1 & run 2 \\
\midrule
GazeFollow AUC $\uparrow$ / min L2 $\downarrow$ & .949 / .047 & .949 / .047 & .950 / .045 & .948 / .047 & .949 / .051 & .949 / .060 & .948 / .049 \\
GWI on hand, point (heatmap)              & 40 (22) & 38 (23) & 38 (22) & 33 (22) & 44 (25) & 21 (12) & 17 (12) \\
Erasure, point (re-pasted $\to$ erased)   & 38$\to$13 & 37$\to$15 & 38$\to$10 & 31$\to$17 & 42$\to$15 & 19$\to$19 & 15$\to$21 \\
Erasure, heatmap                          & 21$\to$10 & 22$\to$10 & 22$\to$10 & 22$\to$10 & 25$\to$10 & 12$\to$12 & 12$\to$12 \\
Moved away, held (80)                     & 4$\to$52 & 4$\to$51 & 2$\to$54 & 5$\to$41 & 5$\to$48 & 4$\to$26 & 4$\to$22 \\
Moved away, empty (79)                    & 1$\to$33 & 1$\to$32 & 3$\to$37 & 1$\to$27 & 3$\to$34 & 3$\to$10 & 3$\to$9 \\
Hand, 156 placements                      & 3$\to$42 & 3$\to$40 & 3$\to$44 & 3$\to$33 & 4$\to$40 & 3$\to$17 & 3$\to$15 \\
Scrambled apple, same placements          & 0$\to$19 & 1$\to$16 & 0$\to$19 & 0$\to$20 & 0$\to$17 & 0$\to$25 & 0$\to$24 \\
Hand $-$ scrambled apple (pp, 95\% CI)    & $+18$ [10, 27] & $+20$ [12, 30] & $+22$ [13, 31] & $+12$ [5, 21] & $+25$ [15, 36] & $-1$ [$-8$, 7] & $-5$ [$-12$, 4] \\
\bottomrule
\end{tabular}
\caption{\textbf{ViTGaze released and retrained on each training set} (two training runs per training set; same training sets, measures and tests as \cref{tab:supp-retrain}). Percentages of GWI photographs or placements; GazeFollow: official evaluation (518 pixels, DARK read-out). Erasure: $p{\leq}.016$ for all models except no-hand (point $p{=}1.0$ and $.25$; heatmap $p{=}.30$ and $.32$); moved empty hand, no-hand: $p{=}.07$ and $.06$, all others $p{<}.001$. Last row: hand coefficient of the regression in \cref{tab:supp-reg}.}
\label{tab:supp-vitgaze}
\end{table*}

\paragraph{Hand statistics.} We ran MediaPipe Hands (up to four hands, detection confidence $\geq$0.3) on the 102,886 single-person GazeFollow training images with an in-frame target. A hand is visible in 41.6\% (42,837 images). In these, the target lies inside a hand box (landmark extent padded by 0.02, normalized) in 19.5\% of images and within 0.05 of one in 33.7\%. The hand boxes cover 2.49\% of the image on average (union of all hands; 1.63\% per hand), so targets fall on hands about 8$\times$ more often than area predicts. The boxes cover the hand only, so 19.5\% is a lower bound on how often the target is the hand or what it holds.

\paragraph{Training sets.} \emph{Full}: all 117,727 training images (124,095 annotated heads). \emph{No-hand}: removes the 14,885 single-person images (12.6\%) whose target lies in or within 0.05 of a hand box, leaving 102,842 images; no pixels are masked. These are the 14,421 images of the hand statistics above (33.7\% of the 42,837 with a visible hand) plus 464 whose raw annotations place the target near a hand but which the preprocessed annotations mark as out of frame. \emph{Random}: removes the same number of other single-person images at random (seed 0), matched for in-frame and out-of-frame targets.

\paragraph{Training.} \emph{Gaze-LLE:} the released training script, unmodified except for an option to set the random seed: frozen DINOv2 ViT-B/14 backbone~\cite{oquab2023dinov2}, decoder trained from random initialization; binary cross-entropy on the heatmap; Adam, learning rate $10^{-3}$ with cosine decay to $10^{-7}$; 15 epochs; batch size 60. Only the data path and the random seed differ between runs (seed 0, the script's default, and seed 1). The script saves a checkpoint after every epoch, evaluates it on the GazeFollow test set and reports the one with the lowest minimum L2; we keep that checkpoint for every run (epochs 14, 13 and 11 for full, random and no-hand in the first run; 14, 13 and 12 in the second). GWI was never used for selection.

\emph{ViTGaze:} the released two-stage recipe~\cite{song2024vitgaze}, on the same three training sets, which, unlike Gaze-LLE, fine-tunes the whole network including its DINOv2 ViT-S backbone (14 epochs at $434\times434$ pixels, then 1 epoch at $518\times518$; 2 GPUs, batch size 48, iterations scaled to the size of each training set). ViTGaze's released training code does not evaluate during training, and its released checkpoint is the final one of its two stages; we therefore keep the final checkpoint of every run. With the stock settings, training can diverge for some random seeds: seed 1 diverged within 350 iterations, and in a 70-iteration check of seeds 2--6 one more (seed 3) started with a similarly high loss; we use seed 0 (the released setting) and seed 2. Results are in \cref{tab:supp-vitgaze}. The effects on GWI are the same in both runs and match those of Gaze-LLE. GazeFollow accuracy varies more between ViTGaze runs than between Gaze-LLE runs (minimum L2 .045--.060), possibly because ViTGaze keeps its final checkpoint rather than the best one; the first no-hand run is the least accurate (.060), the second matches the released model (.049 vs.\ .047).

\paragraph{Accuracy where the target is a hand.} Removing hand-target images could teach a model never to predict a hand, which would be wrong when people do look at their hands. We therefore evaluate all retrained Gaze-LLE models on the GazeFollow test instances whose target lies on or near a hand (\cref{tab:supp-handtarget}). Hands are detected as for the training set (MediaPipe Hands, landmark extent padded by 0.02), and the target is the mean of the annotators' points. Hand targets are about as common in the test set as in the training set: on single-person test images with a visible hand, 18.1\% of annotator points lie in a hand box (training: 19.5\%). The target lies on a hand for 294 test instances (6.1\%) and within 0.05 of one for 599 (12.5\%). On the on-hand instances, the no-hand models are less accurate than the full models of the same run, in both runs: minimum L2 is higher by 0.013 (95\% interval over photographs $[0.005, 0.021]$) and 0.008 ($[-0.002, 0.017]$), average L2 by 0.017 and 0.012, and AUC lower by 0.004 (Wilcoxon signed-rank, all $p{<}.003$ except minimum L2 in run 2, $p{=}.02$); the predicted point lies on the hand in 63\% and 67\% of these instances, against 74\% and 72\% for the full models (exact McNemar $p{<}.001$ and $p{=}.05$). Random removal does not make any of these measures worse (AUC, average L2 and points on the hand unchanged; minimum L2 equal or, in run 2, slightly lower), so the cost comes from removing hand-target images, not from the smaller training set. The same holds within 0.05 of a hand and when the target is defined by a majority of annotators instead of their mean. Where a hand is visible but never the target, all models agree (minimum L2 .046--.049; about 1\% of points on a hand). Because hand targets are rare in the test set, this cost changes overall accuracy by at most 0.002 (\cref{tab:supp-retrain}). Removing hand-target images is thus a trade-off: it reduces the hand bias on GWI from 60--63\% to 38\% of photographs while lowering accuracy on the few images in which people do look at their hands, where the no-hand models still predict the hand in about two thirds of cases.

\paragraph{Limitations.} Two architectures are retrained, Gaze-LLE and ViTGaze, with two runs for each training set; the two runs agree on every GWI comparison (\cref{tab:supp-retrain,tab:supp-vitgaze}), and runs of the same set differ by at most 8 percentage points (Gaze-LLE) and 11 (ViTGaze) in the share of photographs or placements on the hand. The filter uses automatic hand boxes with a 0.05 radius, so some hand-target images (missed hands, held objects beyond the radius) remain in the no-hand set. Gaze-LLE checkpoints are selected on GazeFollow test, where accuracy is also reported; this is the script's standard practice and applies equally to all runs (ViTGaze keeps its final checkpoint), and GWI is independent of it.

\begin{table}[!htb]
\centering
\small
\setlength{\tabcolsep}{3pt}
\resizebox{\columnwidth}{!}{%
\begin{tabular}{l c cc cc cc}
\toprule
& & \multicolumn{2}{c}{Full} & \multicolumn{2}{c}{Random} & \multicolumn{2}{c}{No-hand} \\
\cmidrule(lr){3-4}\cmidrule(lr){5-6}\cmidrule(lr){7-8}
GazeFollow test subset and measure & Released & run 1 & run 2 & run 1 & run 2 & run 1 & run 2 \\
\midrule
\multicolumn{8}{l}{\emph{Target on a hand} (294 instances, 252 photographs)} \\
\quad min L2 $\downarrow$ & .024 & .029 & .032 & .029 & .027 & \textbf{.041} & \textbf{.039} \\
\quad avg L2 $\downarrow$ & .050 & .055 & .057 & .055 & .055 & \textbf{.072} & \textbf{.069} \\
\quad AUC $\uparrow$ & .984 & .983 & .983 & .983 & .983 & \textbf{.979} & \textbf{.980} \\
\quad point on the hand (\%) & 74 & 74 & 72 & 74 & 75 & \textbf{63} & 67 \\
\multicolumn{8}{l}{\emph{Target within 0.05 of a hand} (599 instances)} \\
\quad min L2 $\downarrow$ & .028 & .029 & .032 & .031 & .030 & \textbf{.038} & \textbf{.037} \\
\quad point on the hand (\%) & 51 & 51 & 50 & 50 & 51 & \textbf{40} & \textbf{43} \\
\multicolumn{8}{l}{\emph{Hand visible, never the target} (1,278 instances)} \\
\quad min L2 $\downarrow$ & .046 & .047 & .048 & .048 & .049 & .048 & .048 \\
\quad point on the hand (\%) & 0.9 & 1.2 & 1.0 & 1.3 & 1.3 & 1.1 & 0.7 \\
\bottomrule
\end{tabular}}
\caption{\textbf{Accuracy of the retrained Gaze-LLE models where people do look at a hand.} GazeFollow test instances grouped by where the target (mean of the annotators' points) lies relative to the detected hand boxes (the boxes of the no-hand filter). L2 and AUC: official evaluation code; point on the hand: predicted point (cell center) inside a hand box. Bold: no-hand differs from full of the same run ($p{<}.05$, paired over instances; tests in the text).}
\label{tab:supp-handtarget}
\end{table}

\section{Tracking examples for all models}
\label{sec:supp-tracking}

\begin{figure*}[p]
\centering
\includegraphics[width=\textwidth]{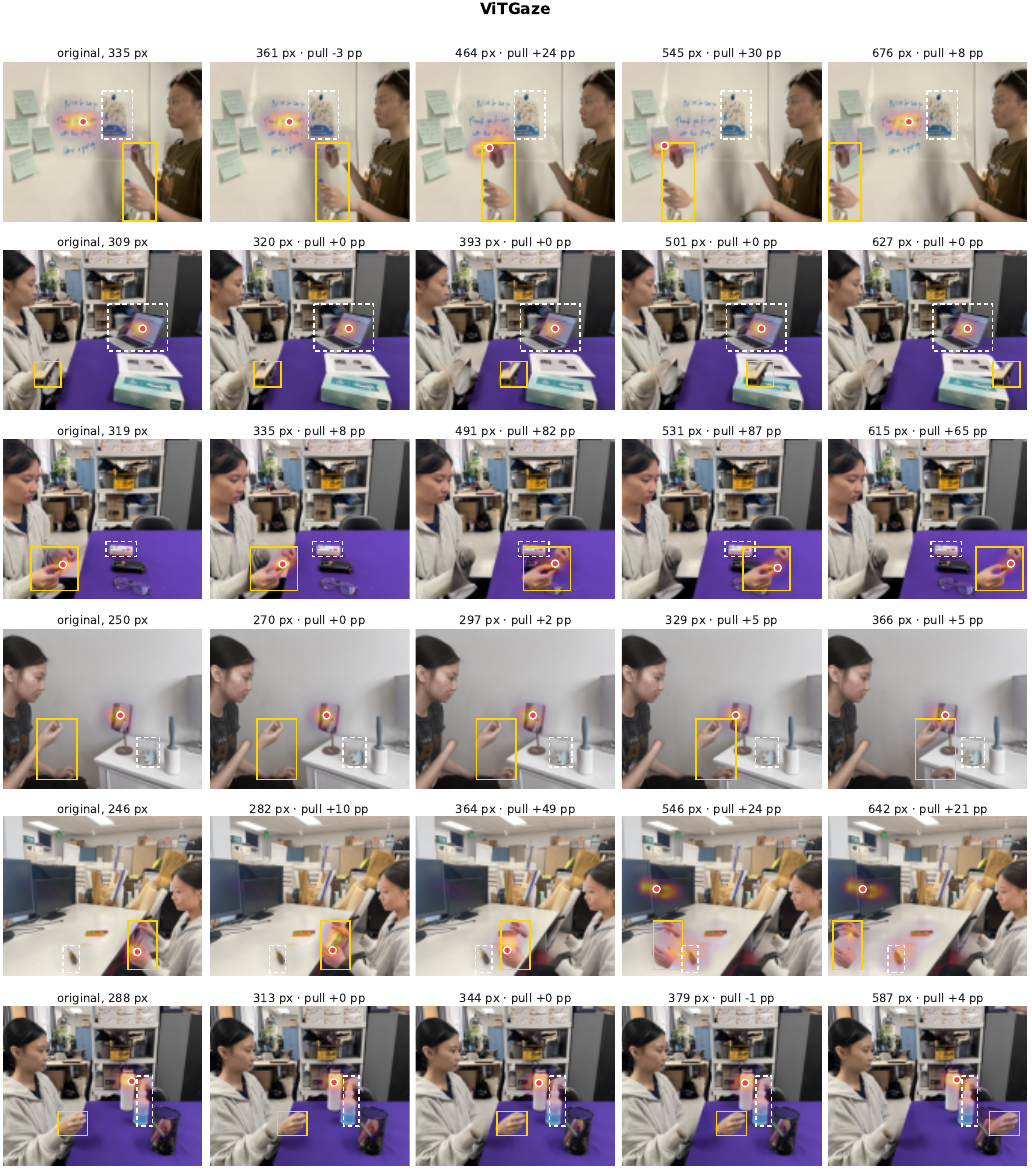}
\caption{\textbf{The prediction follows the hand into the scene: ViTGaze.} Same photographs, placements and conventions as \cref{fig:supp-tracking}.}
\label{fig:supp-tracking-vitgaze}
\end{figure*}

\begin{figure*}[p]
\centering
\includegraphics[width=\textwidth]{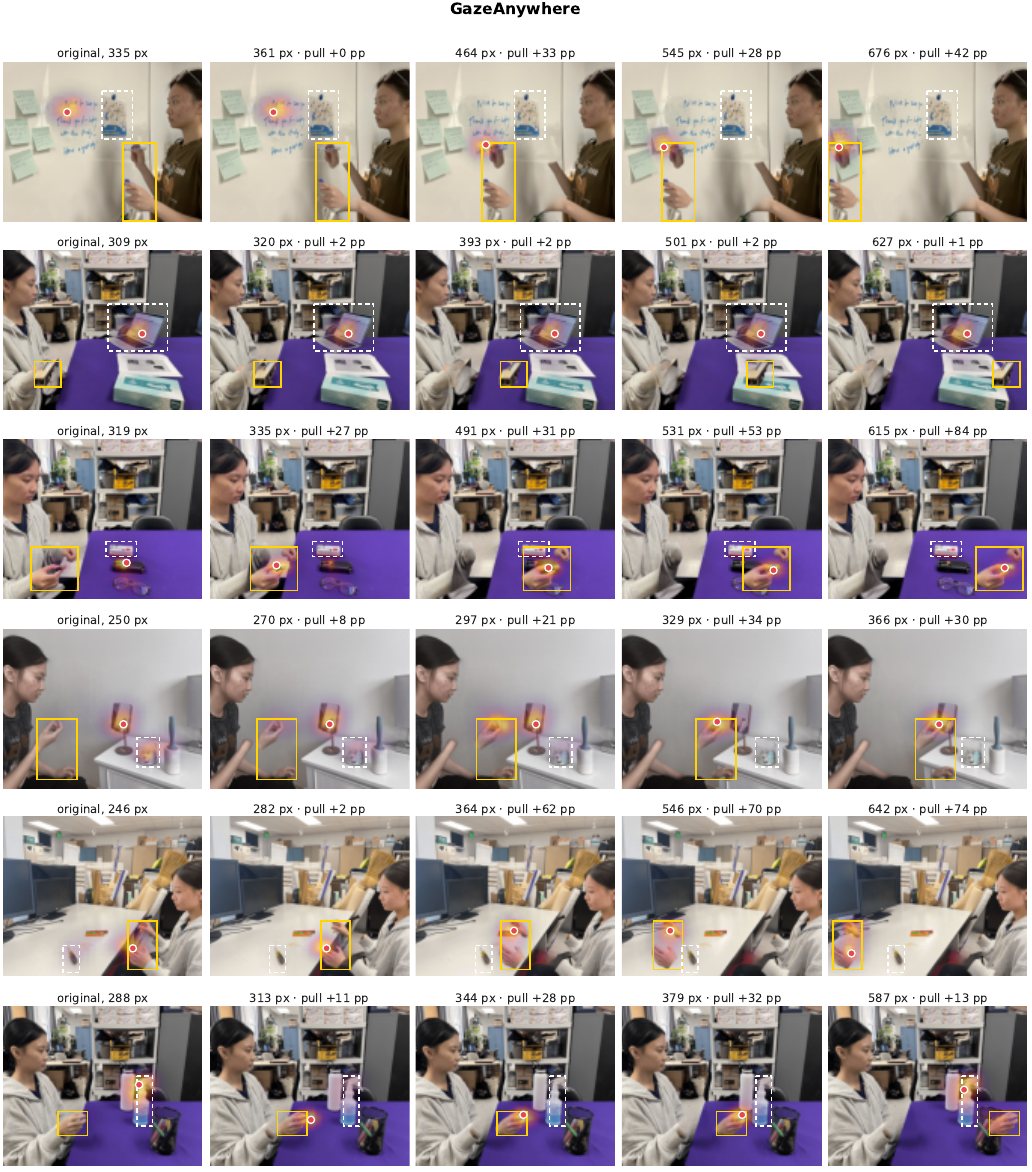}
\caption{\textbf{The prediction follows the hand into the scene: GazeAnywhere.} Same photographs, placements and conventions as \cref{fig:supp-tracking}.}
\label{fig:supp-tracking-gazeanywhere-native}
\end{figure*}

\begin{figure*}[p]
\centering
\includegraphics[width=\textwidth]{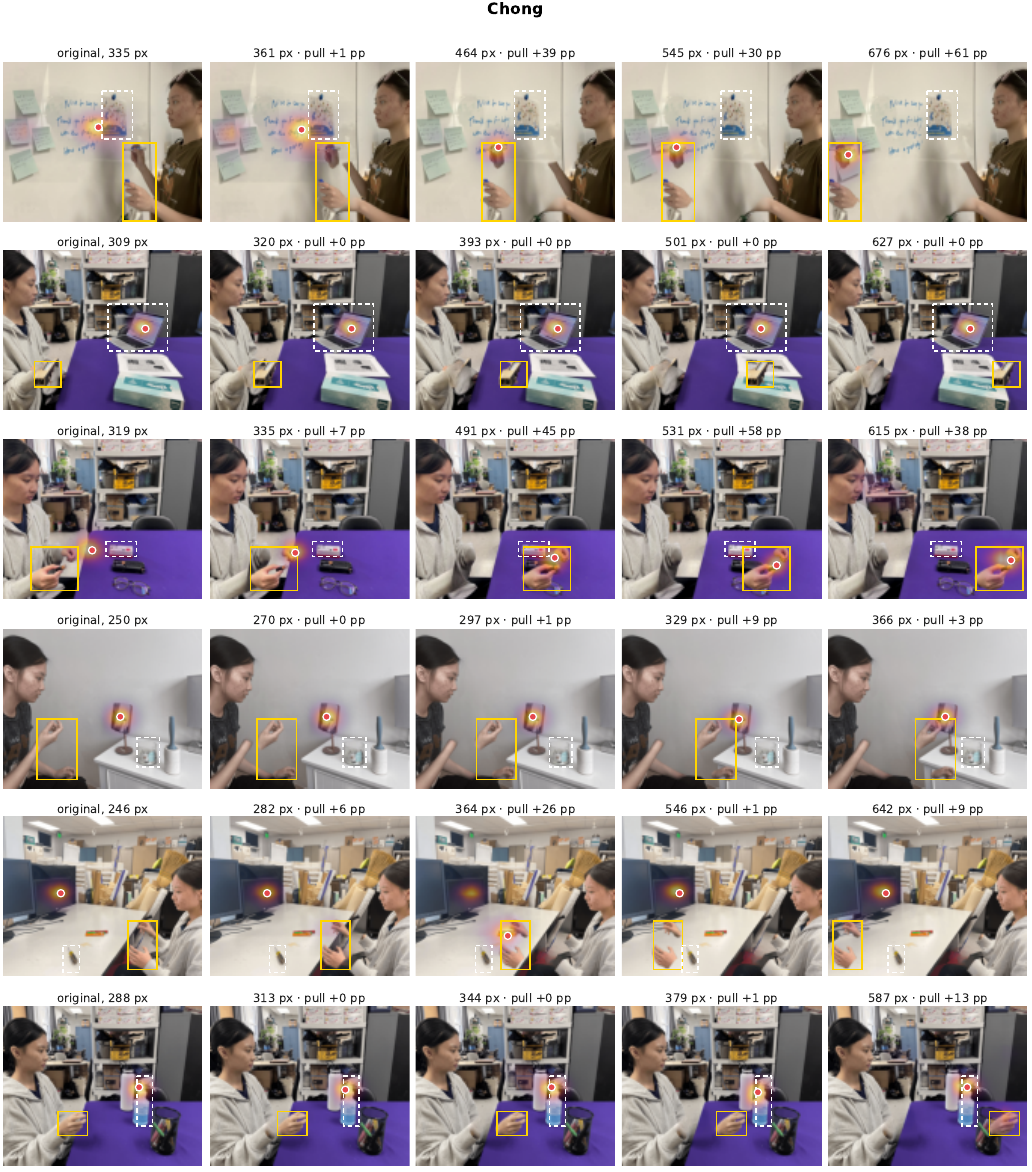}
\caption{\textbf{The prediction follows the hand into the scene: Chong.} Same photographs, placements and conventions as \cref{fig:supp-tracking}.}
\label{fig:supp-tracking-chong}
\end{figure*}

\begin{figure*}[p]
\centering
\includegraphics[width=\textwidth]{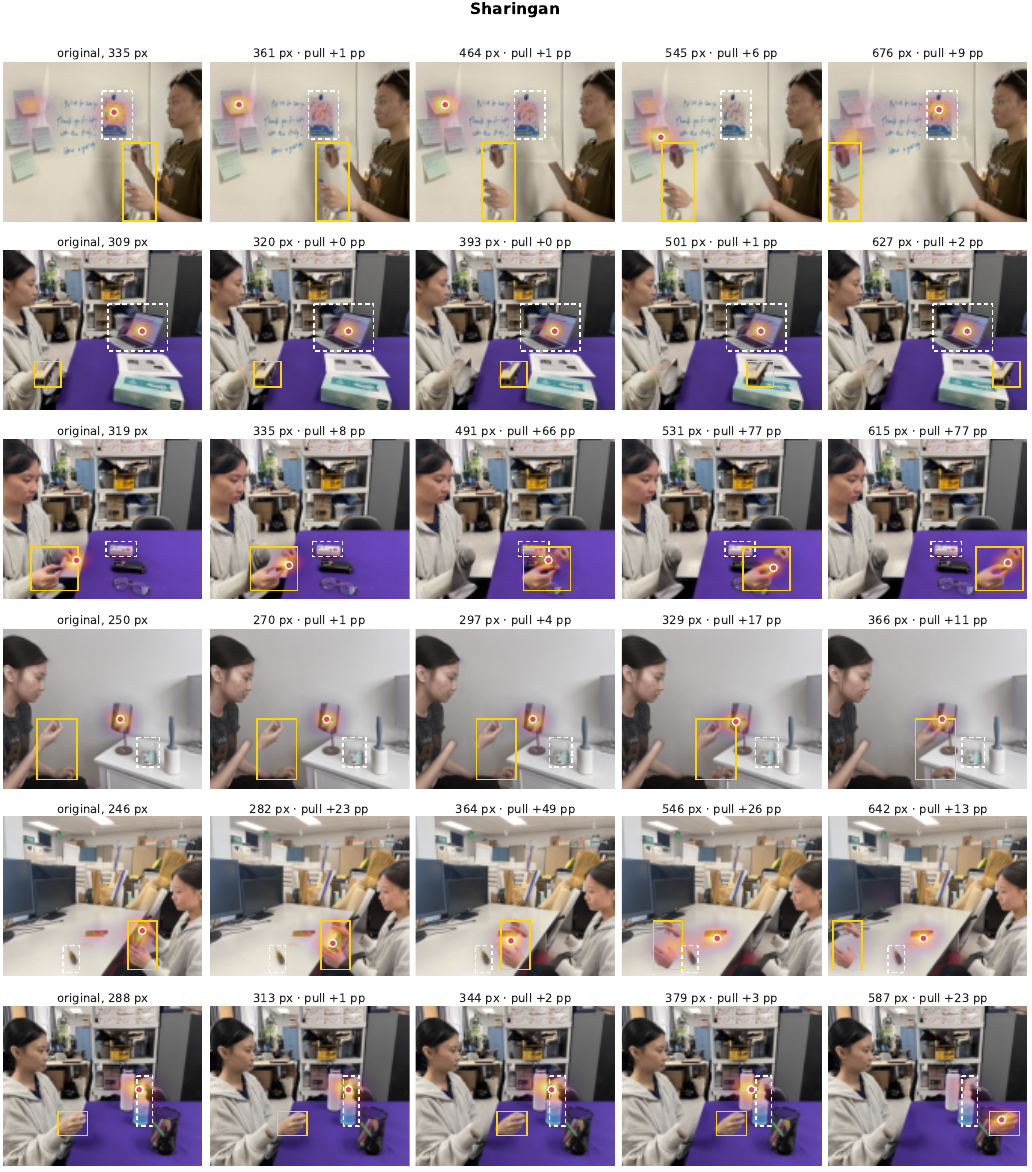}
\caption{\textbf{The prediction follows the hand into the scene: Sharingan.} Same photographs, placements and conventions as \cref{fig:supp-tracking}.}
\label{fig:supp-tracking-sharingan}
\end{figure*}

\begin{figure*}[p]
\centering
\includegraphics[width=\textwidth]{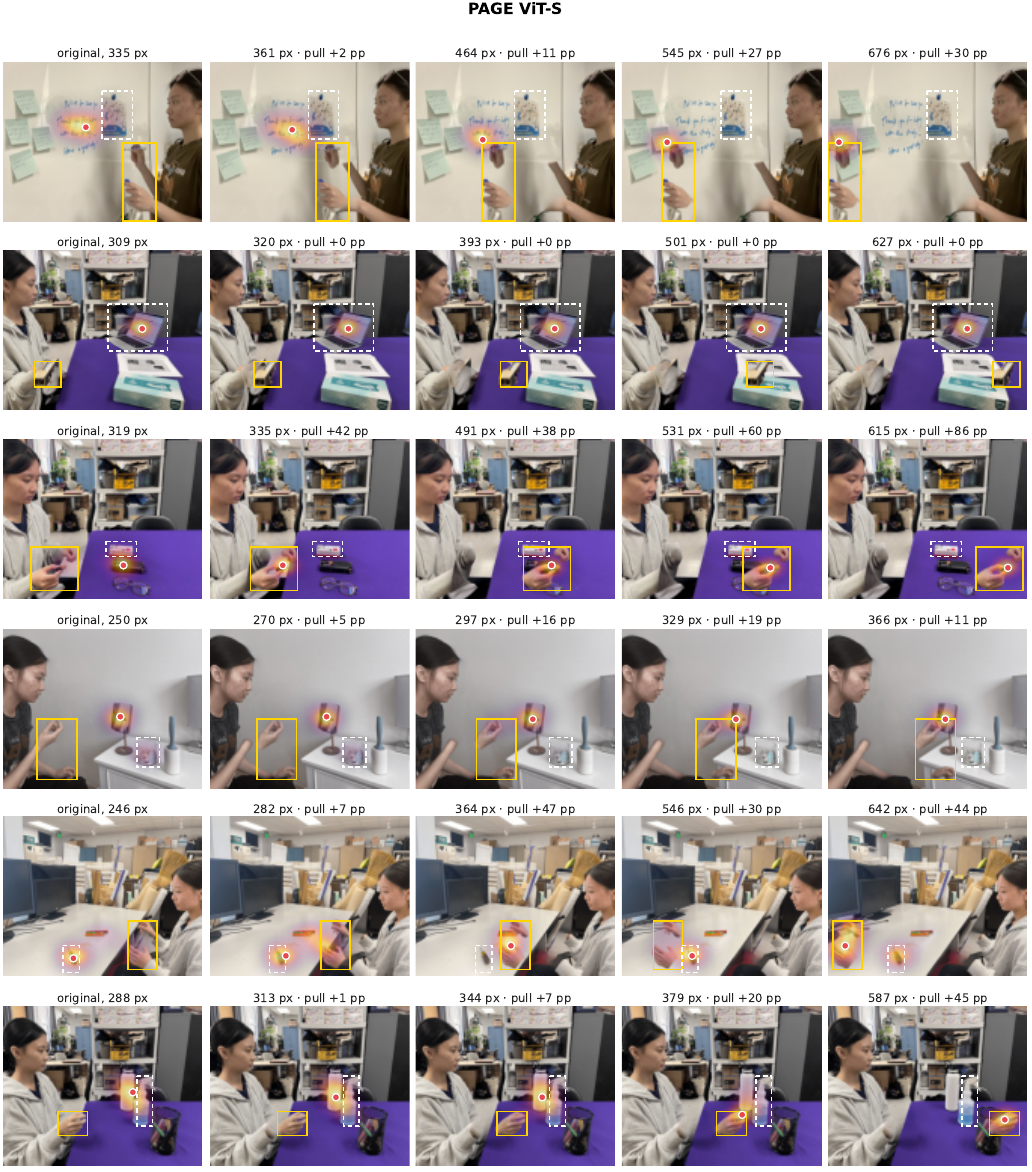}
\caption{\textbf{The prediction follows the hand into the scene: PAGE ViT-S.} Same photographs, placements and conventions as \cref{fig:supp-tracking}.}
\label{fig:supp-tracking-page-vits}
\end{figure*}

\begin{figure*}[p]
\centering
\includegraphics[width=\textwidth]{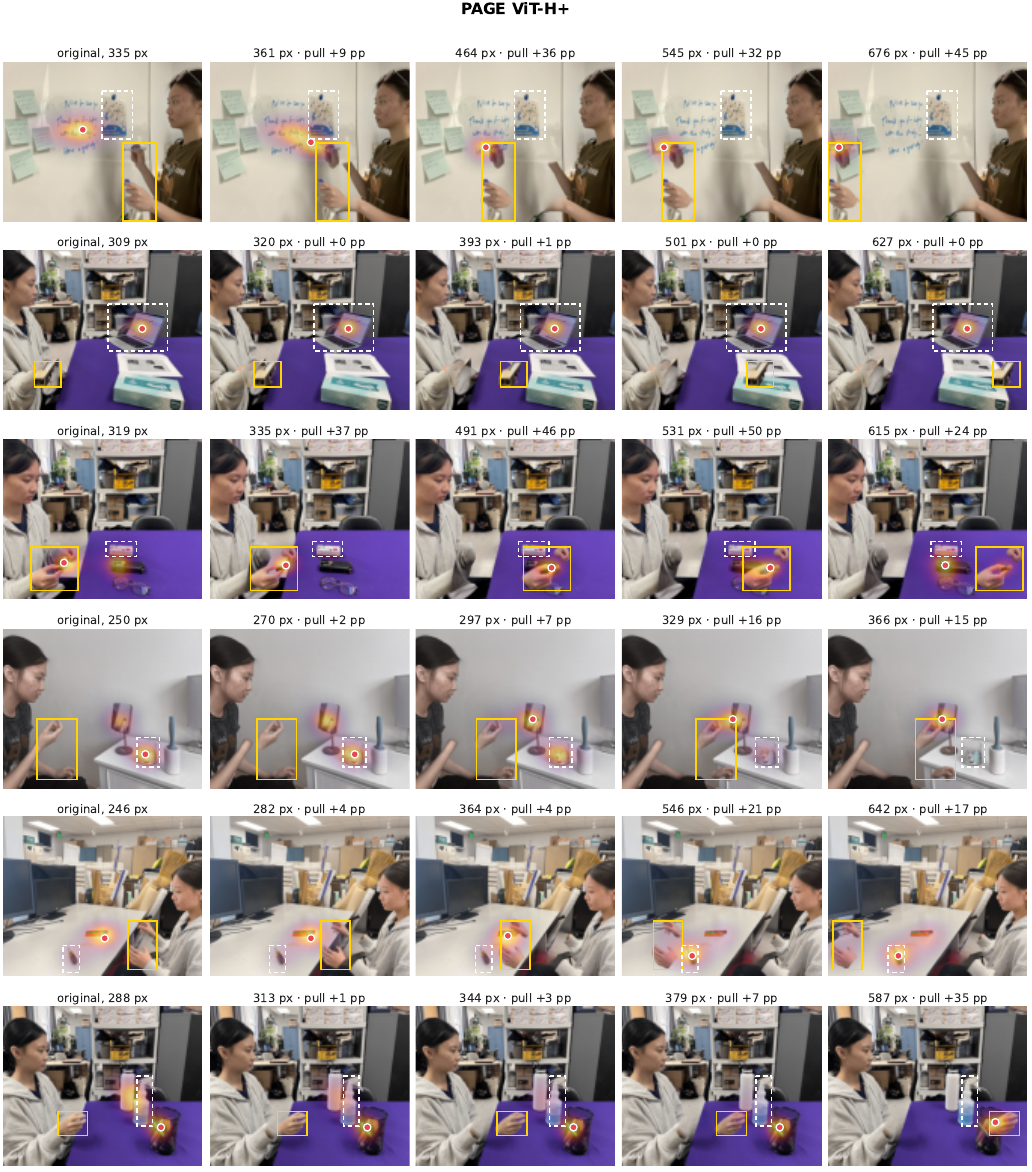}
\caption{\textbf{The prediction follows the hand into the scene: PAGE ViT-H+.} Same photographs, placements and conventions as \cref{fig:supp-tracking}.}
\label{fig:supp-tracking-page-vithplus}
\end{figure*}

\begin{figure*}[p]
\centering
\includegraphics[width=\textwidth]{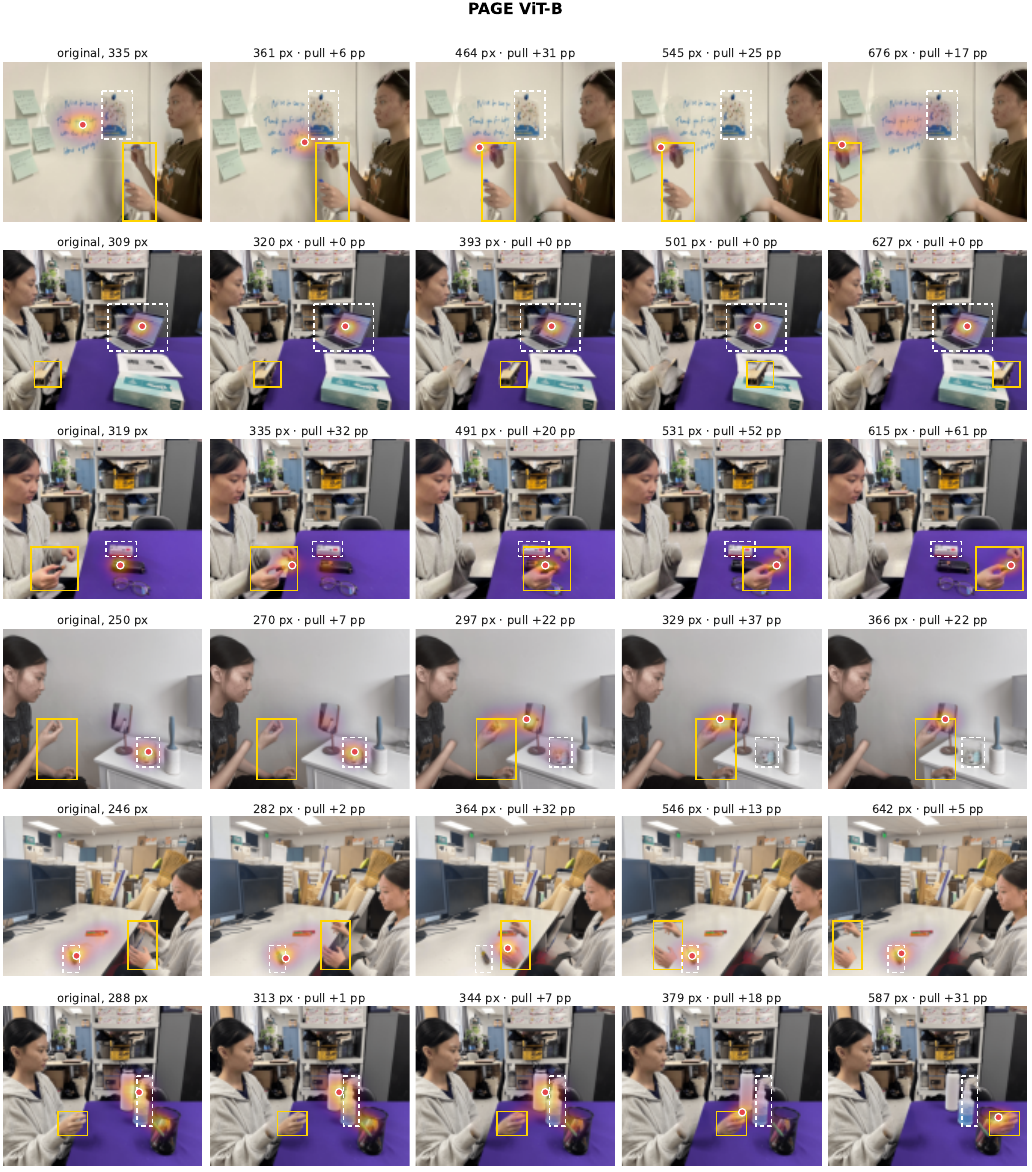}
\caption{\textbf{The prediction follows the hand into the scene: PAGE ViT-B.} Same photographs, placements and conventions as \cref{fig:supp-tracking}.}
\label{fig:supp-tracking-page-vitb}
\end{figure*}

Figs.~\ref{fig:supp-tracking-vitgaze}--\ref{fig:supp-tracking-page-vitb} repeat \cref{fig:supp-tracking} for the other seven gaze models, on the same example photographs and placements.

\end{document}